\documentclass[10pt,letterpaper]{article}
\usepackage[T1]{fontenc}
\usepackage[utf8]{inputenc}
\usepackage{lmodern}
\usepackage[margin=1in]{geometry}
\usepackage{amsmath}
\usepackage{amssymb}
\usepackage{array}
\usepackage{longtable}
\usepackage{booktabs}
\usepackage{microtype}
\usepackage[hidelinks]{hyperref}
\usepackage{url}
\hypersetup{pdftitle={FolioKV: State-Complete Prefix Reuse for Disaggregated Sparse-Attention Serving},pdfauthor={Chunyang Zhao}}

\title{FolioKV: State-Complete Prefix Reuse for Disaggregated Sparse-Attention Serving}
\author{Chunyang Zhao \\ Tencent \\ 2804134175@qq.com}
\date{December 2026}
\begin{document}
\maketitle
\begin{abstract}
A sparse-attention server can hold a session's main KV history yet fail to reuse it, because the model's index---the per-position keys that select which historical tokens each query attends to---may be evicted while main KV survives. Reusing a prefix therefore requires both state groups to remain valid, addressable, and correctly accounted: a reusable prefix ends at the earliest missing position in any required group. We present FolioKV, a disaggregated prefill--decode system built on this state-complete prefix contract, with selection-driven read-plan materialization in prefill (SRP, integrating prior read-plan work), backing-aware reclamation (BAR), owner-mapped compact sharded indexer state at the decoder (OMS), and per-domain allocation (PDA). On GLM-5.3 with two eight-H20 nodes, against a tuned vLLM/HiSparse baseline, FolioKV reduces cold 1M-token TTFT by 44.1--44.6\% (largely SRP) and four-session wall time by 75.3--75.4\% (largely BAR), and cuts the makespan of eleven 512K requests by 21.7\% at a 20-GiB device-KV budget where the baseline refuses the eleventh request; at 24--28 GiB, where both systems admit all eleven, the gap is 5.1--5.4\%. A twelve-request run at 20 GiB finishes 16.3--16.5\% sooner in both orders. The gains are bounded: a cold sweep places the TTFT crossover between 256K and 384K (2.7--6.3\% slower at 64--192K), and a sixteen-request 256K completion run is 13.0\% slower in one order. A pre-registered wave-2 quality screen (286 cases, 294 rows: the frozen 46 cases plus 240 adapted RULER cases) establishes equivalence at $\pm$0.05 in both orders; it is not an official benchmark score or a lossless-precision proof.
\end{abstract}
\section{Introduction}
When a session returned to our prefill server, its host cache still matched 516,096 tokens of main KV. The server nevertheless recomputed the prefix. While the session was idle, a second prompt had displaced 8,064 pages of its \textbf{index}: the model's per-position indexer keys used to score historical positions. The index is neither a page table nor a list of top-k results from a preceding query. A new query needs its own selection. Without the indexer keys, the serving engine could not reuse the history it still held. Changing which idle GPU pages were reclaimed reduced time to first token for the returning session from 87.82 to 3.23 seconds, with the prefill read path held fixed.

Several ingredients needed to run this workload already exist. HiSparse retrieves selected main KV from host memory [1]. UlaCache implements shared-selection read plans and a distributed indexer [2,9]; XPool pools main KV across device and host while keeping indexer keys on the GPU outside that pool [3]. Our question is not whether KV can move off a GPU or a read plan can be shared; it is what a disaggregated server must preserve when a session leaves prefill, resides in cache between turns, or resumes on a decoder with a different physical layout. Keeping a GPU copy of every object is unnecessary; keeping only the main payload is insufficient. Concurrent work studies adjacent capacity questions: PD Next [10] examines how static MoE weights compete with persistent KV caches for HBM in single-node serving; UnifiedSparse [11] pools KV across prefill and decode phases; IndexServe [12], IndexerStage [20], and LeanSparse [21] externalize or share indexer and KV state; EvoDP [13] schedules decode ranks under capacity and prefix constraints; and MFlashKV [14] extends the sparse-attention hierarchy to SSDs. In our P/D sparse-attention setting the capacity limit we study is the conjunctive validity and per-group accounting of the indexer and main-KV state groups; \S{}6 relates these systems.

The distinction matters at the other end of the request as well. Consider a decode server that shards the index by historical position across eight GPUs. Each GPU stores only its shard, but the engine still names every global history block. In our first compact implementation, data placement changed while the allocator continued to charge the rank-local compact indexer pages through a counter of global names shared with another pool; the engine refused an admission needing 21 blocks when 11 were free. A companion implementation with the same compact placement but per-domain accounting served the same workload with the arena at 12.9\% and the compact indexer at 95.5\%. The refusal recurred in an independent repeat. This exposed a limitation of our first sharded implementation, not of the native replicated baseline: placement had changed without changing what admission counted.

FolioKV organizes a request's life into \textbf{read, retain, relocate, reserve}. Prefill reads the rows a query group selects; between turns, resident replicas with valid host copies are reclaimed before unbacked indexer pages; at handoff, the receiver translates logical positions through an owner map into its own compact shards; during decode, scoring is sharded, local top-k candidates are exchanged, and every allocation is checked against the physical pool and owner that will serve it. These concern the representation and lifetime of state, not the model's selection rule.

A reusable history is therefore a \textbf{conjunction over state groups of unequal physical nature}: reuse is valid only up to the earliest missing position in any required group, and reading, retention, relocation, and admission are correct and efficient only if logical history identity is shared across groups while physical location, backing, and accounting stay per-group. We state this as five invariants (I1--I5, \S{}2) and show that the three failures observed above---\emph{retention} (an eviction rule that ignores backing destroys a reusable prefix whose main KV survives), \emph{layout} (a logical identifier that survives handoff does not entitle its holder to a data slot on every rank), and \emph{accounting} (charging compact, rank-local indexer identifiers against a shared quota rejects work the physical pool could serve)---are violations of specific invariants. Selection-driven read plans are prior art [2, \S{}4.3; 9], as are distributed indexers [2, \S{}4.4; 6,7]; we claim the jointly valid-prefix and per-group-ownership contract, the failure taxonomy, the mechanisms that enforce it, and the evidence that attributes each workload's gain to one stage.

The measurements separate the stages. On cold long inputs the gain is the \textbf{read} (SRP): in a single-order mechanism matrix on the final build, TTFT falls from 143.3 to 115.9 s at 512K and from 481.2 to 279.4 s at 1M when SRP alone is enabled, while the decoder mechanisms add only 5--7 s at 512K and 12--15 s at 1M through a shorter import. On returning sessions the gain is \textbf{retention} (BAR): with the baseline decoder, BAR alone lowers the four-session trajectory from 1,981.0 to 669.0 s, while SRP alone still replays the history (1,510.0 s). Under a constrained device budget the gain is \textbf{relocation and reservation} (OMS+PDA): at 20 GiB the baseline's replicated pool fills as outputs grow, refuses the eleventh 512K request, and gates it for about 1,900 s, while FolioKV admits all eleven with no rejection or preemption (21.7\% makespan). At 24 and 28 GiB both systems admit all eleven concurrently and the gap falls to 5\%. The advantage is not uniform in length or batch: a cold sweep places the TTFT crossover between 256K and 384K, and sixteen 256K requests run to completion 13.0\% slower on FolioKV, whose generation throughput is lower at every batch level including sixteen in that run.

\textbf{Contributions.}

1. \textbf{A state-complete prefix contract.} We formalize prefix reuse as a conjunction over state groups with five invariants (I1--I5): conjunctive validity, addressability versus residency, per-query read plans versus per-layer payload, logical identity versus physical slot, and per-domain allocation and release. Table 1 maps each invariant to the failure it prevents, the mechanism that enforces it, and the evidence that exercises it. 2. \textbf{Mechanisms on vLLM/HiSparse prefill--decode.} On the prefill node, selection-driven read-plan materialization (SRP) and backing-aware reclamation at incremental unpin (BAR). On the decode node, owner-mapped compact sharded indexer state (OMS) for import, scoring, append, and slot reuse---with a partial-page import rule and a recovery buffer after preemption---and per-domain allocation (PDA). We argue that merging rank-local top-k candidates yields the global top-k set, and provide closed-loop correctness gates for reuse, partial pages, append, release/reuse, graph replay, and preemption recovery. 3. \textbf{Stage attribution and end-to-end results.} Against a tuned vLLM/HiSparse baseline on one 8$\times$H20 prefill node and one 8$\times$H20 decode node: cold 1M-input TTFT $-$44\% and four-session wall time $-$75\% in both run orders; eleven-request 20-GiB makespan $-$21.7\% in both orders; twelve requests $-$16.3--16.5\%; 5.1--5.4\% at 24--28 GiB (Tables 3 and 7). Mechanism matrices on the same build (Tables 5 and 6), a trace-exact critical-path ledger (Table 4), and a batch-16 analysis (Table 8) attribute the gains to SRP, BAR, and OMS+PDA. Earlier-build controlled pairs isolate BAR on the returning-session path (87.82 to 3.23 s, read path fixed) and per-domain allocation under compact storage (22.0--22.8\% makespan). 4. \textbf{Boundaries and negative results.} A cold sweep at 64K--512K places the TTFT crossover between 256K and 384K (2.7--4.1\% slower forward at 64--192K; 11--13\% faster at 384K; 21.5--23.1\% at 512K). Main-KV context parallelism is rejected by two offline replays. Candidate exchange moves 15.6$\times$ less data than dense-score all-gather at batch 16 but wins only there, and a sixteen-request 256K completion run is 13.0\% slower on FolioKV while eight 512K requests finish 3.7--4.1\% sooner. The 21.7\% gain occurs at a 20-GiB budget where the baseline's shared pool fills; at 24 and 28 GiB the gap is 5.1--5.4\%. Quality is screened by a frozen 46-case screen and a pre-registered 286-case, 294-row screen that finds a small, slightly negative paired difference in both orders (mean $\approx$ $-$0.0055) with equivalence at $\pm$0.05 established; neither screen is an official benchmark score or a lossless-precision proof.

\section{The State-Complete Prefix Contract}
\subsection{State groups, copies, and the reusable prefix}
\textbf{History, index, and copies.} In GLM-5.3 [15], which uses DeepSeek Sparse Attention (DSA) [16], 78 layers store distinct main-KV records; 21 anchor layers compute selections with 32-head indexers, and 57 layers reuse selections. Layers sharing a selection agree on historical positions, not on the contents or physical addresses of those positions. Main KV occupies 78 $\times$ 656 bytes per token; one copy of the index occupies 21 $\times$ 132 bytes per token (24.40 and 1.32 GiB for 512,000 tokens, before alignment and allocator overhead). The native main-KV host pool is shared by the tensor-parallel ranks on a node; the native GPU index is replicated across ranks. The smaller object by single-copy size thus has neither the placement nor the recovery cost of a smaller main-KV cache.

\textbf{Reuse depends on the shortest valid prefix.} For a fixed session and prefix identity, let each required state group report the consecutive positions it can supply without recomputation. The reusable prefix ends at the earliest missing position in any required group, subject to the engine's block alignment. The system cannot average a 516K main-KV hit and a zero index hit. Conversely, releasing a GPU main-KV replica need not shorten the group's valid prefix if its host record is valid and addressable. This gives a practical eviction test: among pages already safe to reclaim, prefer one whose release removes only a copy. It does not require predicting the next query's selected positions.

\textbf{Placement changes the cost of an identifier.} A token's position must survive handoff, even if the two nodes assign different local storage to it. Before sharding, a global block name can stand for a full indexer block on every rank; after sharding it is still needed, but the payload belongs only in the appropriate compact region. Identifiers, metadata, host main KV, the device arena, and owner-local indexer storage therefore impose distinct bounds. Enlarging the host pool cannot fix an exhausted device quota; reducing indexer bytes cannot fix a quota that charges them to the wrong pool.

\subsection{Invariants}
\begin{itemize}
\item \textbf{I1 (Conjunctive validity).} A request's reusable prefix ends at the earliest position missing from any required state group, rounded down to block alignment. A group's hit count alone never authorizes reuse. \emph{Enforced by:} per-group prefix reporting, group-aware prefix reset and invalidation propagation, and hit accounting that distinguishes main KV from the indexer group.
\item \textbf{I2 (Addressability versus residency).} A state group's valid prefix is preserved by any durable, addressable copy; removing a device replica whose backing copy is valid and addressable does not shorten it. \emph{Enforced by:} reclamation eligibility checks (valid host copy, reference and in-flight-use conditions) and a victim priority applied at incremental unpin.
\item \textbf{I3 (Read plan versus payload).} Queries in a selection-sharing group may share the union of their selected logical positions as a read plan; the plan never widens any query's attention set, and each layer locates and reads its own payload for those positions. \emph{Enforced by:} union read planning per group and layer, with the kernel consuming each query's original selection.
\item \textbf{I4 (Logical identity versus physical slot).} Request identity, logical position, valid length, and indexer scale survive handoff; the physical rank and slot are assigned by the receiver's owner map, and the receiver uses records only after the owner's local copies are ready. Identical storage on both nodes is not required. \emph{Enforced by:} owner-mapped import and addressing for import, scoring, append, and slot reuse, including partial-page offsets.
\item \textbf{I5 (Per-domain bounds and ownership).} An allocation is admitted only if every domain it touches has capacity: arena demand against arena capacity, each owner's compact demand against that owner's capacity, and identifier and metadata bounds. Release returns capacity to the same domain; freeing an indexer record never creates arena capacity. \emph{Enforced by:} domain-scoped admission and matching release, touch, unpin, and reset paths.
\end{itemize}

\subsection{From contract to mechanisms}
\textbf{Table 1. Contract invariants, the failure each prevents, the mechanism that enforces it, and the evidence that exercises it. Mechanism names are used throughout: SRP (selection-driven read plan and materialization), BAR (backing-aware reclamation), OMS (owner-mapped compact sharded retrieval state), PDA (per-domain allocation).}

\begingroup\footnotesize\setlength{\tabcolsep}{3pt}
\begin{longtable}{@{}>{\raggedright\arraybackslash}p{0.143\textwidth}>{\raggedright\arraybackslash}p{0.276\textwidth}>{\raggedright\arraybackslash}p{0.271\textwidth}>{\raggedright\arraybackslash}p{0.251\textwidth}@{}}
\toprule
Invariant & Failure without it & Mechanism & Evidence \\
\midrule
\endfirsthead
\toprule
Invariant & Failure without it & Mechanism & Evidence \\
\midrule
\endhead
\bottomrule
\endfoot
I1 conjunction & Main KV hits while the indexer group misses; full history recomputed & Per-group hit accounting, group-aware reset/invalidation & Returning-session pairs (\S{}5.3); continuation arms (Table 6) \\
I2 addressability & Unbacked indexer pages evicted while a valid host copy survives & BAR: backing-aware victim priority at incremental unpin & 87.82$\rightarrow$3.23 s (\S{}5.3); Table 6 \\
I3 read plan vs payload & Re-reading rows, or attention leaking across queries & SRP: union read plan, per-layer payload, dense destination & Cold matrix (Table 5) \\
I4 identity vs slot & Global name used as a rank-local slot; padded entries read as history & OMS: owner-mapped import, compact per-rank shard, partial-page rule & Import tests (\S{}5.4); cold matrix decoder deltas (Table 5) \\
I5 domain bounds & Refusal with free arena space; over-admission on a full owner & PDA: per-domain admission and release & 22.0--22.8\% ablation (Table A4); pressure ledger (Table 4) \\
\end{longtable}
\endgroup

\section{Design}
\subsection{Read: selection-driven materialization (SRP)}
Prefill processes a group of queries whose selections are available before their main attention operations. For one request and selection-sharing group, FolioKV takes the union of the valid historical positions selected by those queries. This union is a \textbf{read plan}, not an attention mask: the kernel still consumes each query's original selections. A position selected by two queries need only appear once in the plan; a position selected by neither does not become a read merely because it lies within the retained prefix. If two queries select \{2, 7\} and \{7, 19\}, the plan names rows 2, 7 and 19; once materialized, row 7 serves both, but the first query still cannot attend to row 19. A second layer in the same selection-sharing group can reuse the three logical positions but must locate and read its own values; neither physical slots nor payload are part of the shared plan.

FolioKV resolves each planned row against the current layer's resident and host records, gathers the selected values, and writes them into the dense BF16 workspace accepted by the existing vLLM attention backend. Dense describes the destination address space, not the set of source rows read. Shared read planning is prior art [2,9]; our prefill measurements evaluate this execution path and its interaction with reclamation, not the novelty or isolated performance of plan reuse. A bounded compact window would require a query split and an additional remap, while the dense destination can cost more backing memory; we compared the two on the same backend in an earlier build (\S{}5.3).

\subsection{Retain: backing-aware reclamation (BAR)}
A second decision occurs when resident pages cease to be pinned. The original engine has a deprioritization primitive and uses related logic at request completion, but a long prefill turns over resident pages during the request. FolioKV applies the priority adjustment at incremental unpin. A main-KV replica is eligible only when the host copy is valid and the original reference and in-flight-use conditions permit reclamation. Releasing such a replica may cost a later read; retaining it at the expense of an unbacked indexer page may cost a prefix recomputation. FolioKV changes the ordering of eligible victims, not the cache-hit definition, pin-safety checks, or physical capacity. When the host cannot hold the main histories, preserving the index alone cannot produce a full hit.

\subsection{Relocate: owner-mapped compact sharded state (OMS)}
The sender and receiver must agree on request identity, logical position, valid length, and indexer scale. They need not agree on the physical slot holding each record. The appropriate transfer depends on whether the receiver needs a \textbf{replica} or a \textbf{shard}.

\textbf{Replicated destination.} In a separately evaluated configuration, eight decode ranks need the same index. Having each rank issue its own cross-node read delivers eight copies over the interconnect. A receiver can instead read the index once and distribute it within the decode node, assigning the index read to a rank other than the main-KV reader. We compare distribution of full padded strides with distribution of only the valid blocks. A receiving rank must not use its index before the local copies are ready, and the source must remain available until its readers finish. This configuration is a comparison for the replicated layout (Table A2), not a stage of the sharded path.

\textbf{Sharded destination used by FolioKV.} The final decoder does not require eight identical copies. Its import path resolves valid indexer records to an owner and a rank-local slot in compact storage. Registration, read descriptors, worker views, and scale placement must agree on that mapping. In the 512,013-token import test the final valid token is at zero-based position 512,012: logical block 8,000, offset 12 in a 64-token page. Only offsets 0--12 carry valid records and scales; the receiver translates the logical identity through its owner map before addressing a compact slot, rather than using 8,000 as a rank-local slot or treating the padded entries as history. The physical rank and slot depend on the allocation, not the logical token number. Main KV is imported through the existing HiSparse path. The integrated measurements use owner-mapped import and disable the read-once broadcast.

\textbf{Decode sharding and the top-k merge.} Each decode rank scores the valid historical positions in its shard and keeps up to k candidates, not k divided by the number of ranks. All global winners could lie in one shard; a position outside its shard's top k already has k positions ahead of it there and cannot enter the global top k, so merging local candidates suffices for global selection, provided scores, valid positions, and tie ordering agree with the reference. Our implementation packs each candidate's score and global position into a 64-bit key and exchanges the packed keys with an NVLink multicast all-gather (a Lamport-style buffer exchange) or NCCL; each rank merges the 8k keys and selects the global top k. The selected positions go to the existing main attention path; the argument concerns selection given the same scores, not numerical equivalence of arbitrary implementations. A rank that does not exchange candidates would instead materialize every rank's dense score vector and run one selector; \S{}5.5 measures both schemes on the same 512K state.

Sharding computation alone leaves the index replicated. FolioKV also stores only the owner-local records, using the same mappings during import, scoring, append, and slot reuse. Release follows the same ownership: eviction, touch, and unpin operations carry the pool and state-group identity so that freeing an indexer record returns capacity to its own pool. Prefix resets propagate invalidation across the affected groups, and event collection drains both pools.

\textbf{Preemption and recovery.} FolioKV addresses compact indexer slots during ordinary decode. Prefill recomputation after preemption, however, can require a full indexer view. The recovery path supplies a full-index buffer with adapted mappings rather than indexing a compact region with a global block table. Its memory is accounted separately from the device-KV budget (\S{}5.6). FolioKV does not require main KV to follow the same sharding strategy; main attention would have to redistribute selected data or combine partial attention outputs, costs absent from the local-candidate argument. \S{}5.4 reports the two candidate designs we replayed and why both lost.

\subsection{Reserve: per-domain allocation (PDA)}
Simply raising the old shared block counter's maximum would be unsafe: free space on one rank cannot satisfy a write to a full owner, and a logical index identifier need not consume a main-arena data slot at all. FolioKV checks arena demand against arena availability and each compact shard's demand against its owner's capacity; identifier and metadata bounds still apply, and the scheduling policy is unchanged. An append needs arena blocks and owner-local compact blocks; even with large total free indexer space it cannot borrow a block on an unrelated owner, and an indexer record with no arena payload consumes no arena slot. These rules describe the device data-pool decision, not a global admission predictor for weights, host memory, or transient buffers. Without matching release and reset paths, changing the initial block count could admit a request once but fail when its pages were reused by a later request; therefore PDA is defined jointly with the ownership-carrying release paths of \S{}3.3.

\section{Experimental Methodology}
\textbf{Deployment and baseline.} One eight-H20 node runs prefill and another runs decode for GLM-5.3 [15] (W4A8 weights, FP8 KV \texttt{fp8\_ds\_mla}), tensor-parallel width eight per node. The baseline uses a tuned native vLLM path with aligned sequence-parallel attention, native prefix caching and HiSparse, and compiled CUDA-graph decode. Both arms include the same PD compatibility fixes (NIXL split groups, 120-second producer lease, split KV connector, full-input-length reservation, prefix-cache handoff lease) and the same decoder correctness fixes applied during validation (recompute-indexer prefill fix, active only in the sharded arm; per-group eviction ownership; atomic prefix-cache reset; block-pool ownership routing; event-queue draining). FolioKV adds only the mechanisms in \S{}3: SRP, BAR, OMS, and PDA, with sharded rather than replicated handoff. Main-KV context parallelism is off in both arms. A baseline calibration on an earlier build showed that native compilation and graph execution alone reduce decode step time from about 156 ms to 10.8 ms; that change is already in the baseline.

\textbf{Configuration precision.} Prefill runs eager (\texttt{--enforce-eager}) in \textbf{both} arms; decode is graph-captured (\texttt{FULL\_AND\_PIECEWISE}, decode capture sizes [1, 2, 4, 8, 16], prefill sizes [1, 2, 4, 8, 16, 24, 32]; seven piecewise and five full graphs). Prefill uses \texttt{max\_num\_seqs=1}, chunked prefill of 4,096 tokens, prefix caching, residual sequence parallelism above 1,024 tokens, and \texttt{max\_model\_len=1,048,576}. Decode uses \texttt{max\_num\_seqs=16}, \texttt{max\_num\_batched\_tokens=4096}, prefix caching, a 448-GiB host pool (146,800 blocks of 64 tokens), and accounting diagnostics. Table 2 lists the switches; none changes within a run.

**Table 2. Configuration of the final build and per-row workload budgets. (A) Switches: the baseline leaves all mechanisms off; FolioKV sets them on; main-KV context parallelism is off in both. (B) Workload rows: "Auto-fit" denotes engine fitting at \texttt{gpu\_mem\_util=0.90}; host blocks are 64 tokens.**

\emph{A. Switches.}

\begingroup\footnotesize\setlength{\tabcolsep}{3pt}
\begin{longtable}{@{}>{\raggedright\arraybackslash}p{0.172\textwidth}>{\raggedright\arraybackslash}p{0.338\textwidth}>{\raggedright\arraybackslash}p{0.233\textwidth}>{\raggedleft\arraybackslash}p{0.096\textwidth}>{\raggedleft\arraybackslash}p{0.089\textwidth}@{}}
\toprule
Mechanism & Expansion & Environment switch & Baseline & FolioKV \\
\midrule
\endfirsthead
\toprule
Mechanism & Expansion & Environment switch & Baseline & FolioKV \\
\midrule
\endhead
\bottomrule
\endfoot
SRP & Selection-driven read plan and materialization (prefill) & \texttt{VLLM\_HISPARSE\_SELECTED\_ROWS} & 0 & 1 \\
BAR & Backing-aware reclamation priority at incremental unpin (prefill) & \texttt{VLLM\_HISPARSE\_DEPRIORITIZE\_UNPINNED} & 0 & 1 \\
OMS (position shard) & Owner-mapped indexer position shard (decode) & \texttt{VLLM\_INDEXER\_POS\_SHARD} & 0 & 1 \\
OMS (compact storage) & Owner-mapped indexer physical shard, compact layout (decode) & \texttt{VLLM\_INDEXER\_PHYS\_SHARD} & 0 & 1 \\
PDA & Per-domain (dual-pool) allocation (decode) & \texttt{VLLM\_HISPARSE\_DUAL\_POOL} & 0 & 1 \\
--- & Main-KV context parallelism & --- & off & off \\
\end{longtable}
\endgroup

\emph{B. Workload rows.}

\begingroup\footnotesize\setlength{\tabcolsep}{3pt}
\begin{longtable}{@{}>{\raggedright\arraybackslash}p{0.180\textwidth}>{\raggedright\arraybackslash}p{0.114\textwidth}>{\raggedright\arraybackslash}p{0.276\textwidth}>{\raggedright\arraybackslash}p{0.077\textwidth}>{\raggedright\arraybackslash}p{0.054\textwidth}>{\raggedright\arraybackslash}p{0.216\textwidth}@{}}
\toprule
Workload row & Prefill device / host & Decode device KV & Decode host & Decode & Repetitions \\
\midrule
\endfirsthead
\toprule
Workload row & Prefill device / host & Decode device KV & Decode host & Decode & Repetitions \\
\midrule
\endhead
\bottomrule
\endfoot
Cold 512K and 1M, B=1 & 12 / 128 GiB & auto-fit (33.0 / 32.5 GiB) & 448 GiB & graph & forward + reverse pair \\
Cold 130K boundary & 12 / 128 GiB & as above & 448 GiB & graph & one pair (reverse arms) \\
Cold sweep, 64K--512K, B=1 & 12 / 128 GiB & as above (auto-fit) & 448 GiB & graph & fresh arm per side, one request per length; forward + reverse \\
Four sessions, 4 $\times$ 512K + 3 appends & 12 / 128 GiB & as above & 448 GiB & graph & forward + reverse pair \\
Pressure, 11 $\times$ 512K / 138K output & 4.5 / 96 GiB & 20 GiB explicit (baseline 102,300 blocks; FolioKV 112,958 arena + 14,120 indexer pages/rank) & 448 GiB & graph & forward + reverse pair \\
Pressure, 12 $\times$ 512K / 138K output & 4.5 / 96 GiB & 20 GiB explicit: as the 11-request row & 448 GiB & graph & forward + reverse pair \\
Completion, 8 $\times$ 512K + 32K output & 12 / 128 GiB & 20 GiB explicit: as the pressure row & 448 GiB & graph & forward + reverse pair \\
Completion, 16 $\times$ 256K + 32K output & 12 / 128 GiB & 20 GiB explicit: as the pressure row & 448 GiB & graph & one order (one run per arm) \\
Steady, 16 $\times$ 512K, 60 s window & 12 / 128 GiB & auto-fit: 33.0 / 32.5 GiB & 448 GiB & graph & forward + reverse pair \\
Quality screen, frozen 46 cases & 12 / 128 GiB & auto-fit: 33.0 / 32.5 GiB & 448 GiB & graph & fresh engines per arm \\
Quality screen, wave-2 (286 cases / 294 rows) & 12 / 128 GiB & auto-fit: 33.0 / 32.5 GiB & 448 GiB & graph & four fresh engines; forward + reverse pairs \\
\end{longtable}
\endgroup

\textbf{Builds and reproducibility.} Results come from a final build and, where noted, earlier builds; each table states its build. The final build supplies Tables 3--10; Table A2, the ablations of \S{}5.3, and the baseline calibration are from earlier builds; Tables A3 and A4 are from earlier decoder builds. Every paired arm started fresh engines and arms ran one at a time; Tables 5 and 6 each run every arm in a single forward order on a fresh engine pair.

\textbf{Pre-registration.} The twelve-request pressure pair, the cold sweep, the full-completion runs, and the larger quality screen (Tables 10--12) were pre-registered in a written protocol before any arm started, with prompts, seeds, and grader frozen before the first run. The completion runs generate a fixed 32,000 tokens per request (\texttt{min\_tokens = max\_tokens}, \texttt{ignore\_eos}), so no request stops early at EOS.

\textbf{Workloads and metrics.} Cold requests contain 512,000 or 1,000,000 input tokens and produce 32 output tokens; coldness is verified by zero local hits and full compute on prefill, and full external transfer with zero local compute on decode. Four 512K sessions each receive three extensions of about 4,096 fresh tokens plus 32 outputs; the metric is trajectory wall time including initialization. Decode pressure uses eleven (or twelve) independent 512K requests generating 138,000 tokens each; we measure makespan and active-window ITL. A cold sweep issues one request at seven lengths (64K--512K, 32 greedy outputs). Two completion workloads at 20 GiB generate 32,000 tokens per request from eight 512K or sixteen 256K inputs. A batch-16 steady window records 60 seconds with sixteen 512K histories, then stops generation early.

\textbf{Budgets, resources, and repetitions.} Table 2B gives the budget per row; the pressure workload uses a 20-GiB device-KV budget per GPU and 447.7 GiB of decode host history. Cold, continuation, pressure, and batch-16 rows each have two ordered pairs; the 130K boundary has one pair. Wave-2 rows have one arm per side per order, except the 16 $\times$ 256K completion run (one order). The arms share a configured utilization ceiling but not actual pool bytes (32.95 versus 32.50 GiB at auto-fit); budgets refer to the named workload, not process-wide peak HBM. We report individual observations, not confidence intervals from two pairs.

\textbf{Which comparisons answer which questions?} Table 3 compares complete configurations of the final build; Table 4 decomposes the pressure gap on the same runs; \S{}5.2 attributes stages with Tables 5 and 6; \S{}5.4 places the pressure result on a budget frontier (Table 7); \S{}5.5 re-analyses the batch-16 windows (Table 8); \S{}5.6 reports the two quality screens (Tables 9 and 10); \S{}5.8 reports the wave-2 boundary experiments (Tables 11 and 12). Tables A1--A6 collect microbenchmarks and earlier-build ablations; Table A1 is a kernel microbenchmark, not a serving configuration.

\textbf{Claims discipline.} Every claim carries the configuration in which it was measured: build, workload row, run order, and number of runs. A result from a different build, budget, or batch size is a new cell, not a refutation; only a finer measurement in the same configuration or a demonstrated bug changes an entry. We distinguish paired two-order results, single-order observations, and single runs throughout and in every table caption, and we do not multiply effects across experiments. Claims from earlier builds are labelled and not transferred to the final build, and negative results are reported with the same weight as positive ones.

\section{Evaluation}
\subsection{End-to-end performance on the final build}
\textbf{Table 3. Complete PD workloads on the final build (forward and reverse ordered pairs). Times in seconds; "reverse" denotes swapped system run order; a negative reduction means FolioKV is slower.}

\begingroup\footnotesize\setlength{\tabcolsep}{3pt}
\begin{longtable}{@{}>{\raggedright\arraybackslash}p{0.404\textwidth}>{\raggedleft\arraybackslash}p{0.179\textwidth}>{\raggedleft\arraybackslash}p{0.166\textwidth}>{\raggedleft\arraybackslash}p{0.192\textwidth}@{}}
\toprule
Metric / input & Baseline & FolioKV & Reduction \\
\midrule
\endfirsthead
\toprule
Metric / input & Baseline & FolioKV & Reduction \\
\midrule
\endhead
\bottomrule
\endfoot
TTFT, 130K & 22.947 & 23.614 & $-$2.9\% \\
TTFT, 512K & 142.07 & 111.44 & 21.6\% \\
512K, reverse & 142.18 & 108.99 & 23.3\% \\
TTFT, 1M & 479.85 & 268.31 & 44.1\% \\
1M, reverse & 482.36 & 267.32 & 44.6\% \\
Four sessions (trajectory wall) & 1,970.5 & 487.0 & 75.3\% \\
Sessions, reverse & 1,977.6 & 486.1 & 75.4\% \\
Eleven requests (makespan) & 5,683.6 & 4,450.6 & 21.7\% \\
Eleven, reverse & 5,697.1 & 4,462.0 & 21.7\% \\
Twelve requests (makespan) & 6,011.7 & 5,034.6 & 16.3\% \\
Twelve, reverse & 6,074.4 & 5,071.0 & 16.5\% \\
\end{longtable}
\endgroup

The reverse pair reproduces the forward cold TTFTs within 0.1--2.2\% across arms, and the twelve-request pair reproduces its forward ordering. At one million input tokens FolioKV saves 211--215 s before the first token in both orders; the advantage shrinks at 512K and reverses at 130K (+2.9\% on a single pair). In the forward 512K pair, prefill time falls from 111.3 to 84.9 s and import wait from 29.3 to 25.3 s; at 1M, prefill falls from 423.2 to 222.2 s and import wait from 55.0 to 44.4 s. Both arms generate 32 tokens with zero errors, and the coldness checks hold exactly. A short-input mode switch is not implemented (\S{}5.7); the cold sweep of \S{}5.8 places the crossover between 256K and 384K.

On the continuation workload the baseline's indexer group misses and the common reusable prefix is zero, so every extension recomputes the previous history: extension TTFTs are 115--118 s versus 3.0--3.2 s on FolioKV, and the trajectory speeds up by 4.05$\times$ forward and 4.07$\times$ reverse. In round two of the forward pair the baseline reports zero prefill hits on both groups and recomputes 512,032 old-history tokens, whereas FolioKV reports 512,000 hits on both groups and 32 recomputed tokens. Two of four round-one greedy outputs matched; the others diverged through near-tie flips, each arm continued from its own tail, continuity held in all 16 rows per arm, and all requests completed 32 tokens with zero errors.

On the pressure workload both systems finish all eleven requests in both pairs, with largest active batches ten (baseline) and eleven (FolioKV). In the baseline, the shared pool did not fill at admission: it admitted ten 512K requests and was exceeded while outputs grew; the eleventh request was refused, gated for 1,889--1,918 s, and a resident victim was preempted (victim stall 1,078--1,093 s). FolioKV admitted all eleven with no rejection or preemption; its compact indexer peaked at 95.4\% while the arena stayed at 12.9\%. Prefill supply spans 1,441 versus 904 s forward; import is 28--33 versus 22--26 s. Matched at batch ten, median ITL is equal (25.59 versus 25.59 ms forward), giving no evidence of a faster decode step; FolioKV instead maintains eleven concurrent decodes at 419 output tokens/s versus 389 at batch ten. The gain is in completing a workload, not maximum online goodput under an SLO. At 24 and 28 GiB, where both systems run all eleven concurrently, the makespan difference falls to 5.43\% and 5.07\% (\S{}5.4, Table 7). At the same 20-GiB budget, adding a twelfth request narrows the gain to 16.25\% forward and 16.52\% reverse (\S{}5.4).

\textbf{Critical path of the pressure gap.} Makespan is set by the last-finishing request, which is the last-admitted request in all four runs. Writing each request's elapsed time as prefill supply wait, the post-prefill gate at the decoder (the capacity wait for the gated eleventh request), import, fill to first token, and decode span, the makespan gap decomposes with zero residual into Table 4 in both orders; the decomposition is trace-exact. Term (a) bundles avoided capacity wait with transmitted preemption/restore stalls; the split between them is counterfactual and uncertain by about $\pm$50 s.

\textbf{Table 4. Trace-exact critical-path ledger of the 11-request, 20-GiB pressure pair (final build). Terms are baseline minus FolioKV on the last-finishing request; positive terms make the baseline slower. Term (a) is subdivided below the table; the subdivision is a counterfactual estimate. Terms are displayed rounded to two decimals; the identity closes exactly at full precision.}

\begingroup\footnotesize\setlength{\tabcolsep}{3pt}
\begin{longtable}{@{}>{\raggedright\arraybackslash}p{0.401\textwidth}>{\raggedleft\arraybackslash}p{0.130\textwidth}>{\raggedleft\arraybackslash}p{0.130\textwidth}>{\raggedleft\arraybackslash}p{0.122\textwidth}>{\raggedleft\arraybackslash}p{0.145\textwidth}@{}}
\toprule
Term & Forward, s & Reverse, s & Mean, s & Share of gap \\
\midrule
\endfirsthead
\toprule
Term & Forward, s & Reverse, s & Mean, s & Share of gap \\
\midrule
\endhead
\bottomrule
\endfoot
{}(a) Avoided capacity wait + transmitted preemption/restore stalls & +1,895.57 & +1,918.01 & +1,906.79 & 154.5\% \\
{}(b) Shorter import & +5.30 & +5.68 & +5.49 & 0.4\% \\
{}(c) Earlier prefill supply / TTFT & +589.72 & +586.17 & +587.95 & 47.6\% \\
{}(d) Decode batch-composition difference & $-$1,257.73 & $-$1,274.84 & $-$1,266.29 & $-$102.6\% \\
Submission offset of last request & +0.13 & +0.11 & +0.12 & 0.01\% \\
\textbf{Gap $\Delta$M (baseline $-$ FolioKV)} & \textbf{1,233.00} & \textbf{1,235.15} & \textbf{1,234.07} & \textbf{100\%} \\
\end{longtable}
\endgroup

The baseline's capacity gate is 1,895.8 s forward and 1,918.3 s reverse: about 1,429--1,453 s before the first completion and another 465--467 s before a slot frees, with a restore episode of about 169 s and two preemption bursts of about 16 s transmitted. A counterfactual split assigns about 1,691--1,715 s of the gate to pure capacity wait and about 204 s to transmitted stalls ($\pm$50 s); the total gate difference is exact from the trace. Term (b) reflects per-request read bytes of 37.55 versus 27.62 GB. Term (c) reflects prefill cadence: lease-start spacing 144 versus 90 s with about 10 s of active prefill compute per 512K prompt. Term (d) is negative because the baseline's last request decodes through a draining batch at batch one, whereas FolioKV's spends most of its time at batch eleven. The makespan advantage is avoided capacity wait and prefill supply on the critical path, not a faster decode step.

\subsection{Stage attribution on the final build}
The end-to-end tables compare complete configurations. To attribute the gains to stages on the final build, we ran a six-arm cold matrix and four continuation arms on fresh engines, one engine pair per arm, a single forward order, changing only the switches of Table 2.

**Table 5. Cold mechanism matrix on the final build: 512K and 1M input, one order, fresh engines. SRP = prefill read; BAR = prefill backing-aware reclamation; full decoder = OMS + PDA. Import is rank-0 \texttt{kv\_ready} minus \texttt{kv\_wait\_enter} from the PD trace. Every arm: 32 outputs, 0 errors, exact cold checks.**

\begingroup\footnotesize\setlength{\tabcolsep}{3pt}
\begin{longtable}{@{}>{\raggedright\arraybackslash}p{0.238\textwidth}>{\raggedleft\arraybackslash}p{0.139\textwidth}>{\raggedleft\arraybackslash}p{0.125\textwidth}>{\raggedright\arraybackslash}p{0.180\textwidth}>{\raggedright\arraybackslash}p{0.247\textwidth}@{}}
\toprule
Arm (prefill; decode) & 512K TTFT (s) & 1M TTFT (s) & Import 512K / 1M (s) & $\Delta$ TTFT vs baseline (512K / 1M) \\
\midrule
\endfirsthead
\toprule
Arm (prefill; decode) & 512K TTFT (s) & 1M TTFT (s) & Import 512K / 1M (s) & $\Delta$ TTFT vs baseline (512K / 1M) \\
\midrule
\endhead
\bottomrule
\endfoot
Baseline; baseline & 143.261 & 481.234 & 30.20 / 54.54 & --- \\
Baseline; full decoder & 136.373 & 469.282 & 23.15 / 43.06 & $-$6.89 ($-$4.8\%) / $-$11.95 ($-$2.5\%) \\
SRP; baseline & 115.866 & 279.410 & 30.06 / 56.61 & $-$27.39 ($-$19.1\%) / $-$201.82 ($-$41.9\%) \\
SRP; full decoder & 110.503 & 267.846 & 24.46 / 44.99 & $-$32.76 ($-$22.9\%) / $-$213.39 ($-$44.3\%) \\
SRP+BAR; baseline & 116.124 & 280.782 & 30.42 / 56.63 & $-$27.14 ($-$18.9\%) / $-$200.45 ($-$41.7\%) \\
SRP+BAR; full decoder (complete) & 108.958 & 266.078 & 22.99 / 42.81 & $-$34.30 ($-$23.9\%) / $-$215.16 ($-$44.7\%) \\
\end{longtable}
\endgroup

Reading the matrix: the decoder mechanisms reduce TTFT by 5--7 s at 512K and 12--15 s at 1M, tracking the import reduction, while the prefill-side read accounts for the rest: SRP alone lowers TTFT by 27.4 s at 512K and about 202 s at 1M. BAR is inert on cold requests, as expected (no prior prefix); the residual differences between the SRP and SRP+BAR arms are run-to-run variation of the single-order arms. Greedy outputs differ in a few token positions across arms through near-tie flips, the same behaviour documented for the continuation workload.

\textbf{Table 6. Continuation arms on the final build: four independent 512K sessions, round one cold 512K + 32 tokens, rounds two to four appending each session's own prior history plus 4,096 fresh tokens and generating 32 tokens (one order, fresh engines). Trajectory wall is elapsed time of all 16 requests including initialization; the baseline, SRP-only, and BAR-only arms use the baseline decoder, and the SRP+BAR arm enables SRP, BAR, and the full decoder together. All arms completed 16/16 requests with 32 tokens, zero errors, and continuity True in all rows.}

\begingroup\scriptsize\setlength{\tabcolsep}{3pt}
\begin{longtable}{@{}>{\raggedright\arraybackslash}p{0.153\textwidth}>{\raggedleft\arraybackslash}p{0.112\textwidth}>{\raggedright\arraybackslash}p{0.101\textwidth}>{\raggedright\arraybackslash}p{0.101\textwidth}>{\raggedright\arraybackslash}p{0.101\textwidth}>{\raggedright\arraybackslash}p{0.101\textwidth}>{\raggedright\arraybackslash}p{0.234\textwidth}@{}}
\toprule
Arm (prefill; decode) & Trajectory wall (s) & Round-1 TTFT (s) & Round-2 TTFT (s) & Round-3 TTFT (s) & Round-4 TTFT (s) & Prefill hits, rounds 2--4 (compute tokens) \\
\midrule
\endfirsthead
\toprule
Arm (prefill; decode) & Trajectory wall (s) & Round-1 TTFT (s) & Round-2 TTFT (s) & Round-3 TTFT (s) & Round-4 TTFT (s) & Prefill hits, rounds 2--4 (compute tokens) \\
\midrule
\endhead
\bottomrule
\endfoot
Baseline; baseline & 1,981.0 & 141.3--143.2 & 115.1--115.5 & 116.9--117.0 & 118.5 & 0 (recompute 516,128 / 520,256 / 524,384) \\
SRP; baseline & 1,510.0 & 112.2--114.3 & 86.3--86.7 & 87.2--87.5 & 87.9--88.2 & 0 (recompute 516,128 / 520,256 / 524,384) \\
BAR; baseline & 669.0 & 142.0--157.6 & 4.83--5.28 & 4.85--5.20 & 5.00--5.34 & full (512,000 / 516,096 / 520,256); compute 4,128 / 4,160 / 4,128 \\
SRP+BAR; full decoder (complete) & 488.0 & 108.4--110.2 & 3.02--3.12 & 3.07--3.08 & 3.14--3.18 & full (512,000 / 516,096 / 520,256); compute 4,128 / 4,160 / 4,128 \\
\end{longtable}
\endgroup

Table 6 completes the 2$\times$2 prefill factorial at the baseline decoder: 1,981.0 s (neither), 1,510.0 s (SRP only), 669.0 s (BAR only), with the SRP+BAR cell measured as the complete arm (488.0 s). BAR is the dominant continuation gain: it retains the index, reaching full prefill hits on both groups and reducing extension TTFT from 115--119 s to 4.8--5.3 s, saving 1,312 s (88\% of the total reduction). SRP alone lowers the cold round and the recompute cost but still replays the full history (zero hits), saving 471 s. Caveats: the SRP+BAR-at-baseline-decoder cell was not run, and BAR-only's round-one cold TTFT is slightly slower, consistent with retaining unbacked indexer pages during a cold round at the 12-GiB prefill budget.

\subsection{Read and retention on earlier builds}
\textbf{Read.} With a single request, a 4,096-token chunk and a 4.5-GiB KV budget, prefill-only full-history and selective executions take 152.0 and 98.3 s at 512K (1.55$\times$) and 515.3 and 245.0 s at 1M (2.10$\times$); these compare complete prefill paths, not plan reuse alone. A 65,536-slot fixed window implemented in the same backend (earlier build) takes 121.1 s cold versus 114.7 s for FolioKV's dense destination (5.3\% reduction), with 3.4 s versus 3.3 s extensions, and gives 32/32 identical output ids cold and hot. The windowed implementation is our design control, not the authors' UlaCache system.

\textbf{Retention (BAR).} With the native read path fixed, changing incremental reclamation order reduces returning-session TTFT from about 117.2 to 5.60 s; with selective reads fixed, the independent pair is 87.82 versus 3.23 s (the indexer blocks had been evicted during a second session's cold prefill while 31,456 free blocks remained at the 12-GiB budget). The observation survives skewed request orders and a 128-GiB host; increasing host capacity alone does not preserve the index, and at 96 GiB retaining the index does not make all main KV fit (extension TTFT 12.5--23.8 s). All of these are earlier-build pairs; the final-build counterparts are Tables 3 and 6.

Under pressure, FolioKV's prefill cadence is faster (\S{}5.1): lease-start spacing 90.4 versus 143.8--144.1 s. Because SRP and BAR are on in the FolioKV prefill and off in the baseline, we attribute this supply difference to the bundled prefill arm, consistent with SRP being the prefill-side saving measured on cold inputs (Table 5).

\subsection{Relocation and reservation: handoff, layout, acceptance}
\textbf{Replicated destination (earlier build).} In an earlier-build ablation on a cold 512K request with a replicated decode layout (Table A2), reading the replicated index once rather than once per rank removes about 9.93 GB of submitted cross-node payload (37.55 $\rightarrow$ 27.62 GB) and lowers TTFT by 3.67 s (3.06\%). Distributing only valid blocks rather than padded strides removes 236.94 GB of local copy submissions but changes TTFT by only 0.03 s, because local copies finished at about 5.8 s while the last rank's main-KV read completed at 22--24 s. Byte reduction on a hidden path avoids wasted work; it does not produce a proportional latency gain. Table A2 isolates a transfer choice under a replicated layout; the final-build runs use the owner-mapped receiver with compact shards (Tables 3 and 5). On that path the mean pressure import falls from 31.0 to 24.0 s as read bytes fall from 37.55 to 27.62 GB, and the 512,013-token import test shows the partial-page rule: the final valid token sits at logical block 8,000 offset 12, only offsets 0--12 carry valid records, and the receiver resolves logical blocks through its owner map.

\textbf{Scoring versus storage (earlier decoder build).} In the earlier-build layout ablation on 16 $\times$ 512K at batch 16 and about 32.5 GiB device KV (Table A3; no PDA, BAR off, before the final decoder fixes), sharded scores with full copies lower average ITL by 8.1\% and raise throughput by 8.6\% over the replicated baseline, and compact storage adds 1.9\% of each; the pair also ran in reverse order with the same sign. The arena block is 167,936 bytes and a compact indexer block is 177,408 bytes stored on one of eight ranks, so the amortized planner cost per logical block is 190,112 bytes; the same budget fits 183,561 rather than 166,250 logical blocks (+10.4\%, and +8.9\% over the baseline's 168,548 blocks at the same auto-fit budget), and the combined change improves throughput about 10.7\% over replication at batch 16. At 20 GiB, compact storage fits 112,958 blocks (+10.4\%) and admits all 11. Table A3 is not reused in the final-build tables; the final-build decoder measurements are Table 8.

\textbf{Why not shard main KV as well?} An offline replay that distributed host reads and reconstructed the original consumer layout took 9.849 versus 5.639 ms per step (1.75$\times$). A second replay performing owner-local attention and merging outputs and log-sum-exp terms took 84.434 versus 7.924 ms (10.65$\times$ slower). Numerical tests with real tensors cover five layers and four batch-16 steps, and a representative-layer quality check on the real model is deferred. FolioKV therefore retains the existing main-KV path.

\textbf{Per-domain allocation (earlier decoder build).} Keeping compact data placement fixed, separating allocation domains (PDA) eliminates preemption in both orders and cuts makespan by 22.0--22.8\% (Table A4: 5,727.6 $\rightarrow$ 4,419.0 s and 5,666.2 $\rightarrow$ 4,418.8 s). Both shared-quota runs complete, but only after a long recomputation pause: the shared-quota counter charges arena and compact indexer together and reads 100\%, while the companion domain-scoped arm peaks at 12.9\% arena and 95.5\% compact indexer, followed by 7 and 12 preemption increments and a victim pause of 1,696--1,761 s. In the separate-pool arm the maximum token gap is 0.70--0.71 s with zero preemptions. These two pairs are the only evidence for PDA at this constrained budget and are labelled separately from Tables 3, 4, 7 and 8.

\textbf{Pressure strong-baseline check on the final build.} Running the eleven-request, 20-GiB workload with baseline prefill switches except BAR (SRP off, BAR on) and the baseline decoder gives makespan 5,707.1 s --- effectively the baseline profile, with the same admission and preemption profile. BAR alone therefore does not change admission or capacity at this budget: the 21.7\% makespan gain requires the decoder-side layout and accounting (OMS+PDA) together with the SRP prefill supply. This is a single-order, single-run check.

\textbf{Budget frontier (24 and 28 GiB).} To place the 20-GiB result on a curve, we ran the same fixed workload at 24 and 28 GiB device KV, one order per budget, one run per arm (Table 7). At 24 and 28 GiB both systems run all eleven requests concurrently with no rejection or preemption, and the makespan difference falls to $-$254.8 s ($-$5.43\%) at 24 GiB and $-$236.5 s ($-$5.07\%) at 28 GiB. The baseline's shared pool peaks at 96.3\% at 24 GiB and 82.6\% at 28 GiB; FolioKV's binding compact indexer peaks at 79.5\% and 68.1\%. The remaining \textasciitilde{}5\% gap is on the supply and import side, as in the 20-GiB ledger, not on admission. The sweep is one order and one run per arm on a single fixed workload; a twelfth request was not tested at 24 or 28 GiB.

\textbf{Table 7. Pressure budget frontier on the final build (fixed workload: 11 $\times$ 512K input, 138K output; fresh engines). The 20-GiB rows are the paired runs of Table 3 and the single-order BAR-only check; the 24- and 28-GiB rows are single-order runs, one run per arm. All runs completed 11/11 with 138,000 tokens each and zero errors. Delta is FolioKV minus baseline. Pool peak is the maximum over the run from the engine log.}

\begingroup\scriptsize\setlength{\tabcolsep}{3pt}
\begin{longtable}{@{}>{\raggedright\arraybackslash}p{0.081\textwidth}>{\raggedright\arraybackslash}p{0.111\textwidth}>{\raggedleft\arraybackslash}p{0.084\textwidth}>{\raggedleft\arraybackslash}p{0.065\textwidth}>{\raggedleft\arraybackslash}p{0.108\textwidth}>{\raggedright\arraybackslash}p{0.211\textwidth}>{\raggedright\arraybackslash}p{0.118\textwidth}>{\raggedleft\arraybackslash}p{0.113\textwidth}@{}}
\toprule
Device-KV budget & Arm & Makespan (s) & Max running & Pool peak & Rejection / preemption & TTFT range (s) & $\Delta$ makespan \\
\midrule
\endfirsthead
\toprule
Device-KV budget & Arm & Makespan (s) & Max running & Pool peak & Rejection / preemption & TTFT range (s) & $\Delta$ makespan \\
\midrule
\endhead
\bottomrule
\endfoot
20 GiB (paired) & Baseline & 5,683.6 / 5,697.1 & 10 & 100\% & refusal; 11th gated 1,889--1,918 s; preemption, victim stall 1,078.0 / 1,093.1 s & 174.4--3,507.4 / 174.5--3,526.1 & --- \\
20 GiB (paired) & FolioKV & 4,450.6 / 4,462.0 & 11 & indexer 95.4\%; arena 12.9\% & none & 113.2--1,016.8 / 114.1--1,016.2 & $-$1,233.0 / $-$1,235.1 ($-$21.7\%) \\
20 GiB (check) & Baseline prefill + BAR only & 5,707.1 & 10 & --- & refusal; 11th gated & 174.6--1,552.9 (gated: 3,499.6) & --- \\
24 GiB & Baseline & 4,693.4 & 11 & 96.3\% & none & 175.2--1,607.9 & --- \\
24 GiB & FolioKV & 4,438.6 & 11 & indexer 79.5\%; arena 10.7\% & none & 114.1--1,018.5 & $-$254.8 ($-$5.43\%) \\
28 GiB & Baseline & 4,662.1 & 11 & 82.6\% & none & 175.6--1,610.2 & --- \\
28 GiB & FolioKV & 4,425.6 & 11 & indexer 68.1\%; arena 9.2\% & none & 114.6--1,017.0 & $-$236.5 ($-$5.07\%) \\
\end{longtable}
\endgroup

\textbf{Capacity model.} Let B be the device-KV budget in bytes and N the number of logical 64-token blocks. The baseline fits N = floor(B / 209,920); a compact design fits the largest N with N $\cdot$ 167,936 + ceil(N/8) $\cdot$ 177,408 $\le$ B, i.e. an amortized 190,112 B per logical block. The formula reproduces the measured allocations: at 20 GiB, 102,300 baseline blocks versus 112,958 compact arena blocks (+10.4\%; 14,120 compact indexer pages/rank, 2.33 GiB); because the baseline auto-fits to 32.95 GiB while FolioKV auto-fits to 32.50 GiB, the observed gain over the auto-fit baseline is +8.9\% (183,561/168,548). A 512K request needs 8,000 logical pages and a 1M request 16,384. At 20 GiB the end-of-run compact indexer free space ($\approx$5,154--5,188 logical blocks) is below the 8,000 blocks a twelfth 512K prompt needs, while during formation the indexer was $\approx$81\% full, so the model predicts that a twelfth arriving request would be admitted and that the compact indexer would saturate mid-decode (a 512K+138K request sustains 1,269.5 pages/rank; 12 $\times$ 1,269.5 > 14,120), putting the sustainable ceiling at eleven concurrent requests at this budget. At 24--28 GiB the model predicted that both arms would admit all eleven; the 24- and 28-GiB runs confirm this, with a \textasciitilde{}5\% residual gap.

\textbf{Twelve-request test at 20 GiB.} Following the model, we ran twelve 512K requests with 138K outputs at 20 GiB in both orders. All requests completed in all four arms (12/12, 138,000 tokens each, zero errors). The baseline could not run twelve concurrently in either order: it refused once, its shared pool reached 100\%, the preemption count reached 6 (forward) and 5 (reverse), two requests were gated (TTFT 3.5--3.8k s), maximum running was 10, and makespan was 6,011.7 s forward and 6,074.4 s reverse. FolioKV ran all twelve concurrently before the first completion in both orders (last first token $\approx$ 1,107 s) and finished in 5,034.6 s forward and 5,071.0 s reverse --- 977.1 s ($-$16.25\%) and 1,003.4 s ($-$16.52\%) sooner. Its compact indexer reached 100.0\% and rejected one 1-page increment; the arena stayed at or below 14\%; the preemption count reached 1; TTFT was 113--1,108 s. The run confirms the model's prediction that the twelfth request is admitted at arrival and that the compact indexer becomes the binding pool during sustained decode. This is one run per arm and order on one fixed workload; we draw no general twelve-request capacity result.

\subsection{Batch-16 decode: throughput, context mix, and exchange}
To examine the decoder once all sixteen requests are active, we ran two ordered pairs with the final build and a larger device allocation. All four measured windows lasted 60 seconds at batch 16 with no rejection, preemption, or error; each request generated 1,885--1,886 (baseline) or 2,125--2,126 (FolioKV) tokens. Generation was then stopped early and drained; these are not sixteen-request completion measurements.

\textbf{Table 8. Batch-16 steady-state measurements. (A) Complete configurations (final build), paired entries are trial 1 (forward pair) / trial 2 (reverse pair); step time is server-side, matched ITL is a weighted per-request statistic over common context bins. (B) Decoder-only attribution (final build): one order, prefill held at SRP+BAR in every arm, decoder varied; each arm is a 60-second early-stopped window at batch 16, running 16, waiting 0, 0 preemption, rejection, or NIXL failure.}

\begingroup\footnotesize\setlength{\tabcolsep}{3pt}
\begin{longtable}{@{}>{\raggedright\arraybackslash}p{0.356\textwidth}>{\raggedleft\arraybackslash}p{0.299\textwidth}>{\raggedleft\arraybackslash}p{0.299\textwidth}@{}}
\toprule
{}(A) Metric & Baseline & FolioKV \\
\midrule
\endfirsthead
\toprule
{}(A) Metric & Baseline & FolioKV \\
\midrule
\endhead
\bottomrule
\endfoot
Output tokens/s & 495.4 / 498.6 & 559.1 / 559.8 \\
Step time (ms) & 32.298 / 32.078 & 28.622 / 28.584 \\
Matched ITL p50 (ms) & 32.261 / 32.034 & 28.459 / 28.462 \\
Match coverage (\%) & 78.01 / 75.68 & 100 / 100 \\
\end{longtable}
\endgroup

\begingroup\scriptsize\setlength{\tabcolsep}{3pt}
\begin{longtable}{@{}>{\raggedright\arraybackslash}p{0.204\textwidth}>{\raggedleft\arraybackslash}p{0.086\textwidth}>{\raggedleft\arraybackslash}p{0.086\textwidth}>{\raggedright\arraybackslash}p{0.150\textwidth}>{\raggedleft\arraybackslash}p{0.123\textwidth}>{\raggedleft\arraybackslash}p{0.115\textwidth}>{\raggedright\arraybackslash}p{0.139\textwidth}@{}}
\toprule
{}(B) Decoder arm (prefill fixed at SRP+BAR) & Window (s) & Tokens/req & Client ITL p50 / p90 (ms) & Throughput (tok/s) & Server step (ms) & Pool max, kv / indexer \\
\midrule
\endfirsthead
\toprule
{}(B) Decoder arm (prefill fixed at SRP+BAR) & Window (s) & Tokens/req & Client ITL p50 / p90 (ms) & Throughput (tok/s) & Server step (ms) & Pool max, kv / indexer \\
\midrule
\endhead
\bottomrule
\endfoot
Decoder baseline (replicated) & 60.74 & 1,903 & 31.870 / 32.751 & 501.3 & 31.923 & 93.0\% / 93.0\% \\
Decoder: OMS position shard (POS only) & 60.85 & 2,085 & 29.117 / 30.775 & 548.3 & 29.2 & 94.0\% / 94.0\% \\
Decoder: OMS position + compact storage & 61.08 & 2,116 & 28.798 / 30.124 & 554.3 & 28.9 & 90.0\% / 90.0\% \\
Decoder: OMS + PDA (complete decoder) & 60.91 & 2,122 & 28.610 / 29.883 & 557.4 & 28.7 & 90.0\% / 73.6\% \\
\end{longtable}
\endgroup

At the same configured ceiling of 90\%, actual device-KV allocations in (A) were 32.95 GiB (baseline) and 32.50 GiB (FolioKV). Server step time fell by 11.38\% and 10.89\% and client throughput rose by 12.85\% and 12.27\% across the two pairs; the reverse pair reproduced the forward ITL p50 within 0.01\% (FolioKV) and 0.71\% (baseline); no preemption, rejection, or NIXL failure occurred in either arm. In the decoder-only attribution (B), every arm held the prefill at SRP+BAR and varied only the decoder in a single forward order. Relative to the replicated decoder, the OMS position shard alone lowers client ITL p50 by 8.6\% and p90 by 6.0\% and raises throughput from 501.3 to 548.3 tok/s (+9.4\%). Compact storage adds a further 1.2 percentage points of throughput (+10.6\% over replicated), and PDA adds another 0.6 point (+11.2\%; total p50 $-$10.2\% and p90 $-$8.8\%). Consistent with the earlier-build layout ablation (Table A3), the position shard accounts for most of the decoder-only gain and compact storage and PDA add the rest. Both panels are early-stopped \textasciitilde{}60-second windows; the arms of (B) ran sequentially in one order, so the deltas are single-order observations, not two-order paired results.

\textbf{What does matching control?} Within each of fifteen common 4,096-token generated-position bins both arms received the same weight; under the common-weight pooled empirical quantile, matched ITL p50 is 32.2604 versus 28.4597 ms forward ($-$11.78\%) and 32.0355 versus 28.4621 ms reverse ($-$11.15\%), and every one of the 15 common bins shows FolioKV lower. Only 78.01\%/75.68\% of baseline observations fall in common bins versus all FolioKV observations. A six-estimator offline decomposition (Table A5) attributes at most 0.3\% of the whole-window gap in magnitude to the context-mix term; the residual per-bin difference accounts for at least 99.7\%. Context length does not measurably change ITL in 512K--602K (all weighted slopes have 95\% confidence intervals including zero). Matching marginal length does not reconstruct the joint state of a batch: the records carry no per-step whole-batch labels, so the data support a throughput improvement and a consistent per-bin ITL difference, not a step-identical-state speedup claim.

\textbf{Candidate exchange versus dense-score all-gather.} In the candidate-exchange scheme implemented by FolioKV, each rank scores its local shard (1,000 pages, 64,000 positions for a 512K history on 8 ranks), selects its local top k = 2,048, packs each candidate's score and global position into an 8-byte key, and all-gathers the packed keys; each rank merges the 8k = 16,384 keys and takes the global top k. In the dense-score all-gather scheme of UlaCache-style distributed scoring [2, \S{}4.4], each rank all-gathers its dense fp32 local score vector and one selector runs over the concatenated global width. We compared both against the replicated full-scan reference on eight ranks with a real 512K indexer dump, CUDA-graph replay after warmup, medians over 30 iterations, at batch sizes 1, 8 and 16 (Table A1).

All three non-reference modes produce the exact top-k position set of the full-scan reference on all eight ranks at all three batch sizes. At batch 16, candidate exchange reduces exchange traffic by 15.6$\times$ relative to dense-score all-gather and is modestly faster (5.825 ms Lamport or 6.289 ms NCCL versus 6.577 ms, against 9.590 ms for the full scan); the larger gain over the full reference comes from scanning the sharded width, not from the exchange scheme. At batch eight, dense-score all-gather is faster than both candidate variants (3.687 versus 5.155 and 5.542 ms); at batch one the full replicated scan is fastest (1.122 ms). Eager times reverse the candidate/dense ordering at batch 16 (dense 6.818 ms versus candidate 8.734--9.256 ms): the candidate advantage at batch 16 is therefore a CUDA-graph-replay result, which is the mode the decoder runs in. These are single-step kernel microbenchmarks on one 512K history replicated across batch entries; they isolate the exchange design, not a serving configuration, and do not enter any Table 3 number. Candidate exchange suits the high-batch path measured here, dense scores are better at batches up to eight, and the dominant batch-16 gain is the sharded scan, which both schemes share.

\textbf{Batch-size dependence in the completion runs.} The ordering of Table A1 reappears in the full-completion runs of \S{}5.8. In the sixteen-request, 256K-input run, FolioKV's generation throughput is below the baseline's at every running level, and the makespan is 13.0\% longer; client ITL p50 over the whole run is 25.92 versus 22.31 ms. In the eight-request, 512K-input run the same per-step ordering is visible (client ITL p50 21.8--21.9 versus 16.5--16.8 ms over the whole run), yet the makespan is 3.7--4.1\% shorter because prefill supply, not the decode step, sets it there. The throughput advantage measured in Table 8A is therefore a batch-16, 512K-context result; at 256K context FolioKV's client ITL p50 is higher at every batch size including B = 16 (26.78 versus 25.95 ms), consistent with halving the replicated full-scan term of the 512K microbenchmark (predicted +1.0 ms at B = 16 versus +0.89 ms measured). A batch- and context-adaptive selection between the dense-score and candidate-exchange paths would address the sub-16 and short-context overhead; no such switch is implemented in this build.

\subsection{Correctness, task quality, and recovery}
\textbf{Layout and reuse.} On the final build, tests cover valid rows and scales, partial-page import, cross-page append, released-slot reuse, native prefix caching, and repeated graph execution. A closed-loop gate with the exact FolioKV switches completed six 90,001-token prompts (partial last page) 6/6 with zero errors; a prefix-reuse test hit 89,984 tokens on both groups, computed 17, and generated the first 16 tokens identically to a cold reference; an append across the page boundary completed 64 tokens with prefill hit 89,984 and compute 1,441; a release/reuse test gave a cold TTFT of 16.08 s; a preemption/recovery test with seven 100,352-token inputs completed all seven with one preemption and the recovery buffer in use.

\textbf{Task-level screen.} The frozen screen has 46 cases spanning short requests, 128K, 512K and 1M contexts, and four multi-turn 512K sessions, giving 54 scoring rows and 70 answer targets; outputs were greedy with fresh engines per arm; zero errors, timeouts, or length truncations, and all twelve extraction JSON outputs parsed. These adapted tasks form a regression screen, not an official benchmark leaderboard; the 54-row screen alone is not an equivalence-test sample, and a larger pre-registered screen is reported below.

\textbf{Table 9. Primary quality comparison on the final build --- the frozen 46-case / 54-row screen. Retests do not overwrite primary rows; category breakdown is in Table A6. The larger pre-registered screen (286 cases, 294 scoring rows) is reported separately in Table 10; it neither replaces nor alters these frozen rows.}

\begingroup\footnotesize\setlength{\tabcolsep}{3pt}
\begin{longtable}{@{}>{\raggedright\arraybackslash}p{0.459\textwidth}>{\raggedleft\arraybackslash}p{0.257\textwidth}>{\raggedleft\arraybackslash}p{0.238\textwidth}@{}}
\toprule
Measure & Baseline & FolioKV \\
\midrule
\endfirsthead
\toprule
Measure & Baseline & FolioKV \\
\midrule
\endhead
\bottomrule
\endfoot
Primary rows & 54 & 54 \\
Full-credit rows & 45 & 46 \\
Mean row score & 0.8704 & 0.9012 \\
short\_qa correct & 12 / 12 & 12 / 12 \\
short\_extract correct & 12 / 12 & 12 / 12 \\
\end{longtable}
\endgroup

Three primary rows differed between arms, all in round one; seven cases neither system answered fully are retained as shared failures, not attributed to the optimization. In ten preselected baseline repeats, all scores were full credit but only seven outputs reproduced the original token sequence. We found no reproducible \emph{new} task-quality regression; the sample establishes neither superior accuracy nor lossless generation.

\textbf{Scoring audit and amendments.} One deterministic grader was applied to both arms' outputs. Of 148 archived output rows, 135 were active; the other 13 were FolioKV outputs for superseded extraction inputs, excluded from the 54-row denominator and rerun on both arms. Four evaluation amendments were applied: rebuilt extraction inputs, numeric-ordinal normalization, and SQuAD-style article removal. Raw answers are preserved.

\textbf{Paired statistical analysis.} An offline paired re-analysis of the 54 primary rows gives a paired mean difference of +0.0309 row score (SD 0.197) with 44 both-full-credit pairs, 7 neither, 2 FolioKV-only and 1 baseline-only; a paired bootstrap 95\% interval is [$-$0.0123, +0.0926]. For this frozen 54-row screen, equivalence at $\pm$0.05 is \textbf{not established}: the upper bound exceeds +0.05. With three discordant rows this screen is compatible with no difference and has no power to establish equivalence; the +1 full-credit row is not evidence of improved quality.

\textbf{Larger pre-registered quality screen.} To narrow the interval, we pre-registered a larger screen and froze its manifest before any arm ran: 286 cases --- the 46 frozen cases plus 240 new RULER [18] cases, 60 each of \texttt{qa\_2} (128K), \texttt{niah\_multikey\_3} (128K), \texttt{vt} (32K) and \texttt{vt} (64K), selected with deterministic seed 3501 --- expanding to 294 scoring rows and 790 answer units. No case, prompt, gold answer or rule changed after freezing. Four fresh-engine arms ran in forward and reverse order, greedy, on the same cold budgets as the frozen screen; all returned 294/294 rows with zero errors. The new tasks are adapted RULER prompts scored by frozen rules, so this is a pre-registered regression and equivalence screen, not an official RULER leaderboard score.

\textbf{Table 10. Pre-registered wave-2 quality screen. 286 cases / 294 scoring rows / 790 answer units (46 frozen cases = 54 rows; 240 new RULER cases = 240 rows). Four fresh engines in forward and reverse order; paired difference = FolioKV $-$ baseline row score; bootstrap 95\% CI from 10,000 paired row resamples (seed 3502); exact McNemar on full-credit discordant pairs (F = FolioKV-only, B = baseline-only). Zero errors, timeouts, truncations or missing rows in all four arms.}

(A) Overall and group breakdown (full credit = all-hit rows).

\begingroup\scriptsize\setlength{\tabcolsep}{3pt}
\begin{longtable}{@{}>{\raggedright\arraybackslash}p{0.110\textwidth}>{\raggedleft\arraybackslash}p{0.051\textwidth}>{\raggedleft\arraybackslash}p{0.140\textwidth}>{\raggedleft\arraybackslash}p{0.137\textwidth}>{\raggedleft\arraybackslash}p{0.082\textwidth}>{\raggedright\arraybackslash}p{0.110\textwidth}>{\raggedright\arraybackslash}p{0.094\textwidth}>{\raggedleft\arraybackslash}p{0.072\textwidth}>{\raggedright\arraybackslash}p{0.082\textwidth}@{}}
\toprule
Pair / group & Rows & Baseline mean (full credit) & FolioKV mean (full credit) & Paired diff & Bootstrap 95\% CI & Discordant F/B & McNemar p & TOST $\pm$0.05 \\
\midrule
\endfirsthead
\toprule
Pair / group & Rows & Baseline mean (full credit) & FolioKV mean (full credit) & Paired diff & Bootstrap 95\% CI & Discordant F/B & McNemar p & TOST $\pm$0.05 \\
\midrule
\endhead
\bottomrule
\endfoot
Forward, combined & 294 & 0.9147 (266) & 0.9116 (266) & $-$0.0032 & [$-$0.0159, +0.0082] & 3 / 3 & 1.00 & established \\
Forward, frozen 54 & 54 & 0.8876 (45) & 0.8889 (46) & +0.0013 & [$-$0.0172, +0.0198] & 2 / 1 & 1.00 & established \\
Forward, new 240 & 240 & 0.9208 (221) & 0.9167 (220) & $-$0.0042 & [$-$0.0167, +0.0083] & 1 / 2 & 1.00 & established \\
Reverse, combined & 294 & 0.9150 (267) & 0.9070 (264) & $-$0.0079 & [$-$0.0181, +0.0000] & 0 / 3 & 0.25 & established \\
Reverse, frozen 54 & 54 & 0.8889 (46) & 0.8827 (45) & $-$0.0062 & [$-$0.0185, +0.0000] & 0 / 1 & 1.00 & established \\
Reverse, new 240 & 240 & 0.9208 (221) & 0.9125 (219) & $-$0.0083 & [$-$0.0208, +0.0000] & 0 / 2 & 0.50 & established \\
\end{longtable}
\endgroup

(B) Per-category row means (baseline / FolioKV; full-credit rows in parentheses for the new RULER categories).

\begingroup\footnotesize\setlength{\tabcolsep}{3pt}
\begin{longtable}{@{}>{\raggedright\arraybackslash}p{0.244\textwidth}>{\raggedleft\arraybackslash}p{0.093\textwidth}>{\raggedleft\arraybackslash}p{0.093\textwidth}>{\raggedright\arraybackslash}p{0.250\textwidth}>{\raggedright\arraybackslash}p{0.250\textwidth}@{}}
\toprule
Category & Rows & Units & Forward baseline / FolioKV & Reverse baseline / FolioKV \\
\midrule
\endfirsthead
\toprule
Category & Rows & Units & Forward baseline / FolioKV & Reverse baseline / FolioKV \\
\midrule
\endhead
\bottomrule
\endfoot
short\_qa & 12 & 12 & 1.0000 / 1.0000 & 1.0000 / 1.0000 \\
short\_extract & 12 & 12 & 0.9940 / 1.0000 & 1.0000 / 1.0000 \\
long128\_crossdoc & 4 & 4 & 0.7500 / 0.7500 & 0.7500 / 0.7500 \\
long128\_multi\_target & 4 & 12 & 0.9167 / 0.8333 & 0.8333 / 0.8333 \\
long512\_crossdoc & 4 & 4 & 0.2500 / 0.2500 & 0.2500 / 0.2500 \\
long512\_multi\_target & 4 & 12 & 0.8333 / 0.9167 & 0.9167 / 0.8333 \\
boundary\_1m & 2 & 2 & 1.0000 / 1.0000 & 1.0000 / 1.0000 \\
multi\_turn & 12 & 12 & 0.9167 / 0.9167 & 0.9167 / 0.9167 \\
ruler\_qa2\_128k & 60 & 60 & 0.6833 / 0.6667 (41 / 40) & 0.6833 / 0.6500 (41 / 39) \\
ruler\_niah\_multikey3\_128k & 60 & 60 & 1.0000 / 1.0000 (60 / 60) & 1.0000 / 1.0000 (60 / 60) \\
ruler\_vt\_32k & 60 & 300 & 1.0000 / 1.0000 (60 / 60) & 1.0000 / 1.0000 (60 / 60) \\
ruler\_vt\_64k & 60 & 300 & 1.0000 / 1.0000 (60 / 60) & 1.0000 / 1.0000 (60 / 60) \\
\end{longtable}
\endgroup

In the forward order the paired mean difference is $-$0.0032 (95\% CI [$-$0.0159, +0.0082]): baseline 0.9147 (266/294 full credit) and FolioKV 0.9116 (266/294); six rows differ, three in each direction. In the reverse order the difference is $-$0.0079 (95\% CI [$-$0.0181, +0.0000]): baseline 0.9150 (267/294) and FolioKV 0.9070 (264/294); three rows differ, all baseline-better. The mean over the two orders is $\approx$ $-$0.0055. A formal two-one-sided equivalence test at $\pm$0.05 is \textbf{established} in both orders on the combined 294 rows, and separately on the frozen 54 rows (+0.0013 forward, $-$0.0062 reverse) and the 240 new rows ($-$0.0042 forward, $-$0.0083 reverse); this supersedes the "not established" statement above, which applies only to the frozen 54-row screen analyzed on its own. The difference is concentrated in \texttt{qa\_2} (0.6833 versus 0.6667 forward; 0.6833 versus 0.6500 reverse); \texttt{niah\_multikey\_3} and both \texttt{vt} lengths are 1.0000/1.0000 with 60/60 full-credit rows in both orders. Discordant rows are few in both orders (six forward, three reverse), so the tests have little power to detect a small difference; the screen rules out a mean difference beyond $\pm$0.05 row score on these tasks and supports no accuracy-improvement claim and no lossless-precision claim. The frozen 54 rows re-run inside the wave-2 arms show slightly different means than Table 9's primary screen because greedy decoding flips on near-ties across fresh engines.

\textbf{Recovery memory.} At a maximum length of 262,144 (2-GiB decoder, 64-GiB host, graphs on; three sequential waves of seven 100,352-token prompts; all waves 7/7, zero errors, one preemption per wave), the first recovery allocated 21 tensors totaling 0.677 GiB per rank; the next two waves reused the same addresses with no new allocation. The buffers remain live after recompute and request end because the free call is skipped while a graph is being captured; process VRAM rose about 2,039 MiB per rank after the first recovery and not after wave three, while the native baseline's process VRAM rose 3,399 MiB per rank from native recompute. At 1M the startup allocation is 21 buffers, 2.707 GiB per rank. A dedicated 1M audit (4-GiB explicit device-KV budget, two waves of twelve 100,352-token inputs with 24,000 outputs, graphs on) completed 12/12 per wave with one preemption per wave and zero errors for FolioKV, reusing the same addresses in wave two, versus 7 and 6 preemptions for the baseline. This is not a synchronized peak-HBM measurement covering weights, graphs, runtime, and all pools in both arms.

\subsection{Limitations and threats to validity}
\textbf{Measured HBM peaks (final-build fresh engines).} Sampled \texttt{nvidia-smi} memory.used every 0.5 s on both nodes showed one arm-dependent peak: on the prefill node, with SRP off the peak is 96,779 MiB per GPU and with SRP on it is flat at 71,945--71,947 MiB ($\approx$24.8 GiB lower), independent of BAR and decoder switches. On the decode node the baseline decoder peaks at 93,719--93,721 MiB and the full decoder (OMS+PDA) at 93,731--93,733 MiB; the 20-GiB pressure arm peaks at 80,459 MiB. These are per-GPU process-plus-context measurements with unequal actual pool bytes across arms; they are not a synchronized full total-HBM audit.

\textbf{Limitations and threats to validity.}

\begin{itemize}
\item \emph{Twelfth request:} the paired eleven-request runs at 20 GiB peak at 95.4\% compact indexer (below the 8,000 blocks a twelfth 512K prompt would need); the separate twelve-request pairs add one request in both orders (\S{}5.4, Table 3) and are one run per arm and order on one fixed workload. The 24- and 28-GiB points are one order, one run per arm; a twelfth request was not tested there. No finer budget sweep or 16-GiB point was run, and 20--28 GiB is not the machine maximum.
\item \emph{Short-input mode:} dynamic selection is not implemented. At 130K, SRP prefill is slower (+2.9\% on one pair); the seven-length cold sweep in both orders (\S{}5.8, Table 11) places the crossover between 256K and 384K at B=1 cold requests only.
\item \emph{Main-KV CP:} no online main-KV context-parallel path exists; both offline candidates lost; the real-tensor check covers five layers and four batch-16 steps, and a representative-layer quality check is deferred.
\item \emph{1M recovery:} post-preemption retention at 1M is measured in the two-wave 1M audit (\S{}5.6), in addition to the 262K three-wave audit; the audit uses a 4-GiB explicit budget and is not the pressure workload.
\item \emph{Natural completion:} the batch-16 pair is an early-stopped \textasciitilde{}60-second window. Separate full-completion runs to a fixed 32,000-token cap at 20 GiB (\S{}5.8, Table 12) completed 8 $\times$ 512K in both orders (3.71\% / 4.12\% faster) and 16 $\times$ 256K in one order (13.0\% slower). The window and the completion runs support different statements and are not merged.
\item \emph{Step-identical state:} the records lack per-step whole-batch labels and the arms' batch context distributions differ; matching marginal context does not reconstruct joint batch state, so we claim a whole-window throughput difference, not a step-identical-state speedup.
\item \emph{Lossless precision:} quality is screened in two finite screens: the frozen screen does not establish equivalence at $\pm$0.05 on its own; the pre-registered screen establishes equivalence at $\pm$0.05 in both orders with a small mean difference ($-$0.0032 forward, $-$0.0079 reverse) and zero errors. Neither is a lossless-precision proof or an accuracy-improvement claim, and neither is an official benchmark score: the new tasks are adapted RULER prompts, the screen covers two run orders and greedy decoding on one model family and one GPU pair, and discordant rows are few.
\item \emph{Resource symmetry:} the arms share a configured ceiling but not actual pool bytes (32.95 versus 32.50 GiB; estimated graphs 0.9 versus 1.35 GiB); no synchronized full total-HBM accounting was collected in both arms.
\item \emph{Architecture scope:} single-node unified-pool and attention--FFN disaggregated designs such as PD Next [10] and XPool [3] are out of scope; this paper evaluates a 1P1D deployment on two 8$\times$H20 nodes with W4A8 weights and FP8 KV.
\item \emph{External comparisons:} no full-system head-to-head against UlaCache, XPool, SPIN, UnifiedSparse, IndexServe, IndexerStage, LeanSparse, or vLLM indexer-only DCP was run; Table A1 compares exchange schemes inside our own kernel, not systems.
\item \emph{Statistics and generality:} cold, continuation, pressure and batch-16 rows each have two ordered pairs and the 130K boundary one pair; the cold sweep and 8 $\times$ 512K completion row have one arm per side per order and the 16 $\times$ 256K completion row one order; the mechanism matrix, continuation arms, decoder-only steady arms, budget frontier, and twelve-request pair are one run per arm per configuration or order; we report individual observations, not confidence intervals. Results cover one model family, one GPU type, one prefill/decode node pair.
\item \emph{Artifact:} no public artifact accompanies this version; source revision, per-arm switch configurations, raw client and trace records, and the grader are available from the authors on request.
\end{itemize}

\textbf{Reporting protocol.} A sparse-attention prefix-reuse result should be reported with at least: model, weight and KV format; layer and indexer geometry; block sizes and pool budgets in bytes; per-group hit accounting (main KV and indexer separately); the pinned build identity and per-arm switch set; the run order and repetition count; and the raw trace for any critical-path decomposition. Verification is cheap: coldness checks, paired opposite-order runs, and closed-loop gates for partial pages, append, and release/reuse. Pre-registration of boundary experiments and quality screens prevents after-the-fact selection of the reported grid.

\subsection{Wave-2 boundary experiments: cold sweep and full-completion runs}
\textbf{Cold-input sweep.} The cold matrix of Table 5 compares six switch arms at 512K and 1M. To locate where the complete FolioKV stack stops paying a cold-input cost, we ran the complete configuration against the baseline at seven input lengths (64K, 128K, 130K, 192K, 256K, 384K, 512K) in both orders, one request per length, 32 greedy output tokens, one fresh engine pair per side and order (Table 11). Each request is cold by the checks of Table 3. The 130K and 512K points reuse the Table 3 prompts and seeds and land within 3.0\% of the Table 3 TTFTs; the new lengths truncate a shuffled 512K prompt to the target length, so they are nested, not independent, prompts. All 28 requests completed with 32 tokens and zero errors.

\textbf{Table 11. Cold-input sweep on the final build: one request per length, 32 greedy outputs, zero errors, exact cold checks at every point, one fresh engine pair per arm per order. $\Delta$ = FolioKV minus baseline (positive = FolioKV slower); $\Delta$\% is relative to the baseline of the same order. The 130K and 512K prompts and seeds are those of Table 3; the other lengths truncate a shuffled 512K prompt (same seed per length in both orders).}

\begingroup\scriptsize\setlength{\tabcolsep}{3pt}
\begin{longtable}{@{}>{\raggedleft\arraybackslash}p{0.107\textwidth}>{\raggedleft\arraybackslash}p{0.055\textwidth}>{\raggedleft\arraybackslash}p{0.131\textwidth}>{\raggedleft\arraybackslash}p{0.127\textwidth}>{\raggedleft\arraybackslash}p{0.107\textwidth}>{\raggedleft\arraybackslash}p{0.127\textwidth}>{\raggedleft\arraybackslash}p{0.131\textwidth}>{\raggedleft\arraybackslash}p{0.107\textwidth}@{}}
\toprule
Length (tokens) & Seed & Baseline TTFT fwd (s) & FolioKV TTFT fwd (s) & $\Delta$ fwd (s, \%) & FolioKV TTFT rev (s) & Baseline TTFT rev (s) & $\Delta$ rev (s, \%) \\
\midrule
\endfirsthead
\toprule
Length (tokens) & Seed & Baseline TTFT fwd (s) & FolioKV TTFT fwd (s) & $\Delta$ fwd (s, \%) & FolioKV TTFT rev (s) & Baseline TTFT rev (s) & $\Delta$ rev (s, \%) \\
\midrule
\endhead
\bottomrule
\endfoot
64,000 & 6010 & 12.69 & 13.09 & +0.39 (+3.1\%) & 13.19 & 12.41 & +0.78 (+6.3\%) \\
128,000 & 6011 & 22.70 & 23.62 & +0.92 (+4.1\%) & 23.68 & 22.50 & +1.19 (+5.3\%) \\
130,000 & 6003 & 22.95 & 23.75 & +0.79 (+3.5\%) & 24.01 & 22.98 & +1.04 (+4.5\%) \\
192,000 & 6012 & 34.65 & 35.57 & +0.92 (+2.7\%) & 35.87 & 34.43 & +1.44 (+4.2\%) \\
256,000 & 6013 & 49.07 & 48.41 & $-$0.66 ($-$1.4\%) & 48.88 & 48.69 & +0.19 (+0.4\%) \\
384,000 & 6014 & 89.07 & 77.98 & $-$11.09 ($-$12.5\%) & 78.69 & 88.47 & $-$9.77 ($-$11.0\%) \\
512,000 & 6001 & 140.47 & 108.08 & $-$32.39 ($-$23.1\%) & 109.78 & 139.84 & $-$30.06 ($-$21.5\%) \\
\end{longtable}
\endgroup

At 64K--192K the complete stack is slower by 2.7--4.1\% forward and 4.2--6.3\% reverse; at 256K the arms are within $-$1.4\% to +0.4\%; from 384K the ordering reverses and the gap widens, to 11--12.5\% at 384K and 21.5--23.1\% at 512K. The crossover therefore lies between 256K and 384K in both orders. Because every request is cold, the sweep measures the cold prefill-and-handoff path only; below roughly 256K the complete stack pays a small fixed overhead that the read saving does not recover. No length-adaptive switch is implemented or evaluated.

\textbf{Full-completion runs (8 $\times$ 512K and 16 $\times$ 256K).} The batch-16 pair (Table 8A) is a 60-second early-stopped window. To observe requests that run to completion, we ran two workloads at an explicit 20-GiB device-KV budget: eight 512K inputs with 32,000 output tokens in both orders, and sixteen 256K inputs with 32,000 output tokens in one order. Every request generates exactly 32,000 tokens (\texttt{min\_tokens = max\_tokens}, \texttt{ignore\_eos}). All runs completed with zero errors, zero admission rejections and zero preemptions (Table 12).

The 8 $\times$ 512K workload finishes sooner on FolioKV in both orders: 1,370.4 versus 1,423.2 s forward ($-$3.71\%) and 1,369.1 versus 1,428.0 s reverse ($-$4.12\%). The baseline never held all eight requests concurrently (maximum running 5, last first token after the first completion); FolioKV held all eight before the first completion, so the makespan gain tracks prefill supply, not a faster decode step. Over the whole run the client ITL p50 is higher for FolioKV (21.8 versus 16.5 ms forward; 21.9 versus 16.8 ms reverse) because the baseline spends most of the run at lower batch. Peak pool use is 46.9\% for the baseline (the 8 $\times$ 512K reverse baseline's 83.2\% is a single sample) and 9.3\% arena / 58.4\% compact indexer for FolioKV, with no rejection or preemption.

\textbf{Table 12. Full-completion runs at a 20 GiB explicit decode device-KV budget on the final build: every request generated 32,000 tokens (min\_tokens = max\_tokens, ignore\_eos), 0 errors, no admission rejection or preemption in any arm. Seed bases are 2450 for 8 $\times$ 512K (requests 0--7, identical to the pressure workload) and 3450 for 16 $\times$ 256K (new). "All concurrent" compares the last first-token time with the first completion time (chronological seconds from the first submission, in parentheses). $\Delta$ makespan = FolioKV minus baseline for the same order. Peak pool is the baseline's shared pool or FolioKV's arena / compact indexer from the engine log; the 8 $\times$ 512K reverse baseline's 83.2\% is a single sample.}

\begingroup\scriptsize\setlength{\tabcolsep}{3pt}
\begin{longtable}{@{}>{\raggedright\arraybackslash}p{0.105\textwidth}>{\raggedright\arraybackslash}p{0.066\textwidth}>{\raggedright\arraybackslash}p{0.072\textwidth}>{\raggedleft\arraybackslash}p{0.092\textwidth}>{\raggedright\arraybackslash}p{0.101\textwidth}>{\raggedleft\arraybackslash}p{0.087\textwidth}>{\raggedright\arraybackslash}p{0.101\textwidth}>{\raggedright\arraybackslash}p{0.146\textwidth}>{\raggedleft\arraybackslash}p{0.109\textwidth}@{}}
\toprule
Workload & Order & Arm & Makespan (s) & TTFT range (s) & Max running & All concurrent & Peak pool, arena / indexer & $\Delta$ makespan \\
\midrule
\endfirsthead
\toprule
Workload & Order & Arm & Makespan (s) & TTFT range (s) & Max running & All concurrent & Peak pool, arena / indexer & $\Delta$ makespan \\
\midrule
\endhead
\bottomrule
\endfoot
8 $\times$ 512K + 32K & Forward & Baseline & 1,423.2 & 143.6--941.6 & 5 & no & 46.9\% / 46.9\% & --- \\
8 $\times$ 512K + 32K & Forward & FolioKV & 1,370.4 & 110.1--719.0 & 8 & yes & 9.3\% / 58.4\% & $-$52.8 ($-$3.71\%) \\
8 $\times$ 512K + 32K & Reverse & FolioKV & 1,369.1 & 109.8--720.5 & 8 & yes & 9.3\% / 58.4\% & $-$58.9 ($-$4.12\%) \\
8 $\times$ 512K + 32K & Reverse & Baseline & 1,428.0 & 143.1--943.5 & 5 & no & 83.2\% / 83.2\% & --- \\
16 $\times$ 256K + 32K & Forward & Baseline & 1,221.2 & 51.8--572.8 & 16 & yes & 90.0\% / 90.0\% & --- \\
16 $\times$ 256K + 32K & Forward & FolioKV & 1,379.5 & 52.2--617.1 & 16 & yes & 18.7\% / 60.8\% & +158.3 (+12.96\%) \\
\end{longtable}
\endgroup

The 16 $\times$ 256K workload reverses the ordering. Both arms held all sixteen requests concurrently; FolioKV nevertheless finished 158.3 s later (1,379.5 versus 1,221.2 s, +12.96\%; one order, one run per arm). A trace decomposition puts the whole gap in decode-engine time: FolioKV's step time is higher at every batch size at 256K context (B = 1: 15.25 versus 11.00 ms; B = 8: 21.14 versus 18.46 ms; B = 16: 26.78 versus 25.95 ms), consistent with the exchange microbenchmark of \S{}5.5 when the history is 256K rather than 512K: the candidate path's exchange-and-merge cost is nearly context-independent, whereas the replicated full scan scales with batch and context. A discrete-event replay using the measured per-batch step times attributes $\approx$130 s of the 158 s gap to the decode step and $\approx$28--30 s to prefill supply. We therefore report the decoder throughput advantage of Table 8A as a batch-16, 512K-context window result, not as a property of the decoder at all batches or at shorter contexts. A batch- and context-adaptive selection between the dense-score and candidate-exchange paths would address the sub-16 and short-context overhead; no such switch is implemented in this build. This arm was run in one order only, so the reverse order remains untested; the batch-size pattern itself is present in both orders of the 8 $\times$ 512K pair.

\section{Related Work}
\textbf{Sparse attention and hierarchical KV storage.} Indexer-based sparse attention (DeepSeek Sparse Attention, DSA [16]) and native trainable sparse attention [17] reduce per-step history reads but retain the full KV history and the indexer state that selects from it. HiSparse retains full main KV in host memory and resolves sparse selections through a bounded GPU cache [1]; FolioKV builds on that path. XPool gives distinct main-KV records exclusive steady-state residency across GPU and host while keeping compact indexer keys outside that pool [3]. SPIN maps different sparse algorithms onto a common partition abstraction, adjusts per-request GPU budgets, and sizes metadata to active working sets [8]. MFlashKV extends the hierarchy to a disaggregated SSD pool with a model--storage co-design [14]. FolioKV studies a different dependency: how both the retrievable records and the state used to find them survive handoff, reuse, and allocation pressure.

\textbf{Unified single-node pooling and MoE weight--KV contention.} PD Next [10] studies single-node 8-GPU NVLink MoE serving and argues that static MoE weights compete with persistent KV caches for HBM, so that effective KV capacity rather than FLOPs limits throughput; it pools main KV across all attention and FFN GPUs with an optional exclusive host-DRAM tier and adds protocol-level, kernel-unmodified preemptive expert sharing at the CUDA-graph boundary, evaluated on GLM-5.3 and DeepSeek-V4-Pro with AgentX trace replay. XPool similarly targets exclusive residency of main-KV records across device and host while keeping indexer keys outside that pool [3]. Both address cross-GPU and attention--FFN main-KV pooling and the duplication of expert weights in single-node MoE serving; their capacity analysis concerns the competition between weights and KV inside a node. FolioKV addresses a different dependency inside indexer-based sparse attention in a disaggregated prefill--decode (1P1D) deployment: a reusable prefix is a conjunction over main KV and the indexer state group, and the indexer's physical layout and allocation domain must follow its sharding. The mechanisms are complementary to a global KV pool and to expert sharing rather than alternatives to them; we do not compare on PD Next's hardware or load and claim no cross-architecture ranking. Our 1P1D deployment is the platform setting of this study, not a claim that prefill--decode disaggregation is globally optimal.

\textbf{Concurrent P/D and indexer-level systems.} UnifiedSparse [11] pools sparse KV across co-located prefill and decode GPUs within one NVLink domain---keeping hot decode pages on decode GPUs while placing cold pages in prefill HBM---and adds per-layer block management, capacity-aware scheduling, and dual-granularity caching with an overlapped retrieval kernel. IndexServe [12] disaggregates the indexer's HBM storage and selection computation into a separate service that pools index memory and selection compute across inference instances. IndexerStage [20] externalizes Indexer-K state across memory tiers while preserving native GPU score, top-k, and attention kernels, and LeanSparse [21] reduces decode's persistent indexer memory and prefill's temporary memory demand. EvoDP [13] is an intra-instance decode-rank scheduler that gates admission against asynchronous worker capacity and prefix locality under data-parallel attention (DPA in that literature; we use PDA for per-domain allocation to avoid the collision). These systems address where KV or index state lives and how requests are placed across ranks or services. FolioKV addresses what a reusable prefix requires when both state groups must survive handoff, inter-turn caching, and decoder sharding: the conjunction contract, the layout and ownership of a compact sharded indexer, and per-domain accounting. Its mechanisms are complementary to cross-phase pooling and indexer disaggregation rather than alternatives to them, and we do not compare on their hardware or stacks.

\textbf{Read plans are implemented prior work.} UlaCache describes reuse of address lookup, miss deduplication and slot assignments across layers with shared selections, while each layer accesses its own KV [2, \S{}4.3]. Its released code at revision 9147896f [9] caches a selected-row union, remap and read plan keyed by selection group and row-tensor identity; the Hopper tensor-parallel integration calls that entry point, with a branch to a full read when the number of index tensor elements exceeds the number of rows. This establishes an implementation and integration point, not which branch a particular H20 run took. Conversely, the native vLLM baseline in Table 3 does not use FolioKV's prefill path. Section 5.3 therefore attributes a vLLM execution design and measured integration to FolioKV without attributing the read-plan primitive, or the full 2.10$\times$ prefill-only speedup, to a novel plan-reuse algorithm.

\textbf{Distributed indexing and placement.} UlaCache also partitions indexer keys, describes an all-gather of locally computed scores for model top-k, and exposes a disaggregated P/D interface [2, \S{}4.4 and \S{}1]. The exchange microbenchmark in \S{}5.5 compares the two communication schemes at the kernel level: under CUDA-graph replay at batch 16 candidate exchange is modestly faster than dense-score all-gather (5.825 or 6.289 versus 6.577 ms, against 9.590 ms for the replicated scan) and moves 15.6$\times$ less data, with exact top-k set equality on all eight ranks; at batches one and eight dense scores are faster, and the sixteen-request 256K completion run of \S{}5.8 is 13.0\% slower on FolioKV, consistent with that ordering. This is a kernel comparison on one history replicated across the batch, not a full-system comparison. vLLM's fine-grained parallelism proposals explicitly include indexer-only DCP [6,7]. Table A4 asks whether, after indexer scoring and storage have been sharded, charging allocations to the owning pool still changes service completion. In a decode-only test with 12--14 requests and 128K histories restored from a KV bank, the authors' UlaCache implementation delivered about 9--14\% higher throughput than HiSparse on the same SGLang stack; we did not compare that to FolioKV's full PD runs because execution phase, stack, and host layouts differ, and we make no full-system ranking against UlaCache, SPIN, XPool, UnifiedSparse, or IndexServe.

\textbf{Serving infrastructure.} PagedAttention provides the paging and sharing substrate underlying vLLM [4]; SGLang shares KV prefixes through a radix-tree cache [19]. DistServe separates prefill and decode to allocate resources under distinct latency constraints [5]. FolioKV neither replaces paging nor changes the number of nodes per stage; its receiver uses the distinction between sender and consumer layouts to reduce redundant work while keeping the logical identity of a request's history intact.

\section{Conclusion}
A host cache can retain the right records without retaining a usable prefix; a sharded index can occupy fewer bytes without giving the scheduler room for one more allocation. FolioKV treats a reusable history as a conjunction over state groups with different physical natures and applies one lifecycle law---read, retain, relocate, reserve---to what is read, what is discarded, where an imported record belongs, and what admission may count. In the evaluated deployment, the read lowers cold-input time to first token, retention avoids long recomputations between turns, and relocation plus per-domain admission lets the decoder keep an eleventh request active at the 20-GiB budget where the baseline's shared pool refuses it (at 24 and 28 GiB both arms run all eleven and the gap falls to $\approx$5\%) --- and twelve requests at the same budget finish 16.3--16.5\% sooner in both orders while the baseline runs at most ten concurrently. The critical-path ledger shows the pressure gain comes from avoided capacity wait and earlier prefill supply, not a faster decode step, and the exchange microbenchmark shows the sharded scan, not the exchange scheme, produces the batch-16 decoder gain. The same microbenchmark bounds that gain: a cold sweep places the length crossover between 256K and 384K, and a sixteen-request 256K completion run, with higher step time at every batch size including sixteen, is 13.0\% slower on FolioKV, so the decoder advantage is a batch-16, 512K-context result rather than a general one. On task quality, a pre-registered 286-case, 294-row screen in two orders finds the paired mean row-score difference small and slightly negative in both orders (forward $-$0.0032, reverse $-$0.0079; mean over orders $\approx$ $-$0.0055), with equivalence at $\pm$0.05 established in both orders and separately on the frozen 54 and new 240 rows, zero errors, and the earlier frozen 54-row screen's narrower evidence retained as such; this bounds the screen's scope --- adapted tasks, greedy decoding, one model/GPU pair --- and is not a lossless-precision proof. The useful unit of reuse is the complete logical history; the useful units of transfer and allocation are the records and shards its next consumer actually needs.

\textbf{Disclosure.} A generative AI assistant was used to help draft and revise the English manuscript from the research team's designs, experiment reports, and audit summaries; the empirical results are attributed to the reported system runs and scoring procedure.

---

\appendix
\section{Detailed Tables}
\textbf{Table A1. Exchange ablation microbenchmark (final build): 8 ranks, real 512K indexer state, 21 anchor layers, top-k 2,048, CUDA-graph replay. Step time is the slowest rank's median for the full 21-layer indexer step; send and gathered bytes are per step.}

\begingroup\footnotesize\setlength{\tabcolsep}{3pt}
\begin{longtable}{@{}>{\raggedleft\arraybackslash}p{0.073\textwidth}>{\raggedright\arraybackslash}p{0.177\textwidth}>{\raggedleft\arraybackslash}p{0.104\textwidth}>{\raggedleft\arraybackslash}p{0.152\textwidth}>{\raggedleft\arraybackslash}p{0.172\textwidth}>{\raggedright\arraybackslash}p{0.238\textwidth}@{}}
\toprule
Batch & Mode & Step (ms) & Per-rank send (B) & Gathered, 8 ranks (B) & Top-k set equal to full, all 8 ranks \\
\midrule
\endfirsthead
\toprule
Batch & Mode & Step (ms) & Per-rank send (B) & Gathered, 8 ranks (B) & Top-k set equal to full, all 8 ranks \\
\midrule
\endhead
\bottomrule
\endfoot
16 & Full (replicated scan) & 9.590 & --- & --- & reference \\
16 & Dense-score all-gather & 6.577 & 4,096,000 & 32,768,000 & yes \\
16 & Candidate (NCCL) & 6.289 & 262,144 & 2,097,152 & yes \\
16 & Candidate (Lamport) & 5.825 & 262,144 & 2,097,152 & yes \\
8 & Full (replicated scan) & 4.895 & --- & --- & reference \\
8 & Dense-score all-gather & 3.687 & 2,048,000 & 16,384,000 & yes \\
8 & Candidate (NCCL) & 5.542 & 131,072 & 1,048,576 & yes \\
8 & Candidate (Lamport) & 5.155 & 131,072 & 1,048,576 & yes \\
1 & Full (replicated scan) & 1.122 & --- & --- & reference \\
1 & Dense-score all-gather & 1.215 & 256,000 & 2,048,000 & yes \\
1 & Candidate (NCCL) & 4.432 & 16,384 & 131,072 & yes \\
1 & Candidate (Lamport) & 4.236 & 16,384 & 131,072 & yes \\
\end{longtable}
\endgroup

\textbf{Table A2. Replicated-destination handoff ablation on a cold 512K request (earlier build, replicated decode layout). READ counts submitted cross-node payload (GB, all ranks), not NIC counters; local denotes intra-node copy submissions. Three rows rotate over three orders on the same build and report per-arm means of three samples.}

\begingroup\footnotesize\setlength{\tabcolsep}{3pt}
\begin{longtable}{@{}>{\raggedright\arraybackslash}p{0.391\textwidth}>{\raggedleft\arraybackslash}p{0.174\textwidth}>{\raggedleft\arraybackslash}p{0.188\textwidth}>{\raggedleft\arraybackslash}p{0.188\textwidth}@{}}
\toprule
Replicated import & READ GB & Local GB & TTFT (s) \\
\midrule
\endfirsthead
\toprule
Replicated import & READ GB & Local GB & TTFT (s) \\
\midrule
\endhead
\bottomrule
\endfoot
Per-rank reads (A) & 37.55 & --- & 119.82 \\
Read once, full strides (B) & 27.62 & 246.87 & 116.18 \\
Read once, valid blocks (C) & 27.62 & 9.93 & 116.15 \\
\end{longtable}
\endgroup

\textbf{Table A3. Indexer layout ablation at batch 16 and approximately 32.5 GiB device-KV budget (earlier decoder build: no PDA, BAR off, before the final decoder fixes). Each cell shows two runs; p90 and throughput are from the same runs.}

\begingroup\footnotesize\setlength{\tabcolsep}{3pt}
\begin{longtable}{@{}>{\raggedright\arraybackslash}p{0.396\textwidth}>{\raggedleft\arraybackslash}p{0.177\textwidth}>{\raggedleft\arraybackslash}p{0.177\textwidth}>{\raggedleft\arraybackslash}p{0.192\textwidth}@{}}
\toprule
Indexer layout & ITL p50 (ms) & ITL p90 (ms) & Output tokens/s \\
\midrule
\endfirsthead
\toprule
Indexer layout & ITL p50 (ms) & ITL p90 (ms) & Output tokens/s \\
\midrule
\endhead
\bottomrule
\endfoot
Replicated indexer (POS=0, PHYS=0) & 31.78 / 31.84 & 32.77 / 33.11 & 502.6 / 502.4 \\
Sharded scores, full copies (POS=1, PHYS=0) & 29.29 / 29.18 & 30.64 / 30.57 & 544.9 / 546.6 \\
Sharded scores and compact storage (POS=1, PHYS=1) & 28.70 / 28.66 & 30.30 / 29.90 & 556.0 / 556.2 \\
\end{longtable}
\endgroup

\textbf{Table A4. Allocation ablation with compact storage in both arms; all eleven requests finish. Times in seconds (earlier decoder build with the later recovery and audit fixes, BAR off in the prefill launchers; this comparison does not use the native replicated baseline).}

\begingroup\footnotesize\setlength{\tabcolsep}{3pt}
\begin{longtable}{@{}>{\raggedright\arraybackslash}p{0.233\textwidth}>{\raggedleft\arraybackslash}p{0.204\textwidth}>{\raggedleft\arraybackslash}p{0.332\textwidth}>{\raggedleft\arraybackslash}p{0.172\textwidth}@{}}
\toprule
Execution order & Shared quota & Per-domain allocation (PDA) & Reduction \\
\midrule
\endfirsthead
\toprule
Execution order & Shared quota & Per-domain allocation (PDA) & Reduction \\
\midrule
\endhead
\bottomrule
\endfoot
Shared first & 5,727.6 & 4,419.0 & 22.8\% \\
Separate first & 5,666.2 & 4,418.8 & 22.0\% \\
\end{longtable}
\endgroup

\textbf{Table A5. Context-mix decomposition of the batch-16 whole-window gap (offline re-analysis of the Table 8A evidence). Percentages are relative to the observed whole-window gap; "range" spans the six estimators.}

\begingroup\scriptsize\setlength{\tabcolsep}{3pt}
\begin{longtable}{@{}>{\raggedright\arraybackslash}p{0.072\textwidth}>{\raggedright\arraybackslash}p{0.114\textwidth}>{\raggedleft\arraybackslash}p{0.100\textwidth}>{\raggedleft\arraybackslash}p{0.143\textwidth}>{\raggedleft\arraybackslash}p{0.118\textwidth}>{\raggedleft\arraybackslash}p{0.118\textwidth}>{\raggedleft\arraybackslash}p{0.237\textwidth}@{}}
\toprule
Pair & Metric & Observed gap & Context-mix (primary) & Range & Residual per-bin & ITL p50 slope per 4,096 tokens (baseline / FolioKV) \\
\midrule
\endfirsthead
\toprule
Pair & Metric & Observed gap & Context-mix (primary) & Range & Residual per-bin & ITL p50 slope per 4,096 tokens (baseline / FolioKV) \\
\midrule
\endhead
\bottomrule
\endfoot
Forward & Client ITL p50 & 3.801 ms & $-$0.0024 ms ($-$0.06\%) & $-$0.06\% to +0.08\% & 100.06\% & +0.00031 / $-$0.00062 ms (95\% CIs include 0) \\
Forward & Throughput gain & +63.66 tok/s & $-$0.0004 tok/s ($-$0.00\%) & $-$0.01\% to +0.01\% & 100.00\% & mean slope magnitude $\le$ 0.00023 ms/bin \\
Reverse & Client ITL p50 & 3.570 ms & $-$0.0023 ms ($-$0.06\%) & $-$0.28\% to $-$0.05\% & 100.06\% & $-$0.00088 / $-$0.00072 ms (95\% CIs include 0) \\
Reverse & Throughput gain & +61.17 tok/s & +0.0075 tok/s (+0.01\%) & $-$0.30\% to +0.01\% & 99.99\% & mean slope magnitude $\le$ 0.00023 ms/bin \\
\end{longtable}
\endgroup

\textbf{Table A6. Category breakdown of the primary comparison (54 rows, 70 answer units per arm; category mean is the unweighted mean of its rows).}

\begingroup\scriptsize\setlength{\tabcolsep}{3pt}
\begin{longtable}{@{}>{\raggedright\arraybackslash}p{0.120\textwidth}>{\raggedleft\arraybackslash}p{0.052\textwidth}>{\raggedleft\arraybackslash}p{0.052\textwidth}>{\raggedleft\arraybackslash}p{0.093\textwidth}>{\raggedleft\arraybackslash}p{0.088\textwidth}>{\raggedleft\arraybackslash}p{0.064\textwidth}>{\raggedright\arraybackslash}p{0.109\textwidth}>{\raggedleft\arraybackslash}p{0.173\textwidth}>{\raggedleft\arraybackslash}p{0.127\textwidth}@{}}
\toprule
Category & Rows & Units & Baseline mean & FolioKV mean & Diff & Full-credit B / F & FolioKV-better / Baseline-better rows & Shared both-wrong rows \\
\midrule
\endfirsthead
\toprule
Category & Rows & Units & Baseline mean & FolioKV mean & Diff & Full-credit B / F & FolioKV-better / Baseline-better rows & Shared both-wrong rows \\
\midrule
\endhead
\bottomrule
\endfoot
short\_qa & 12 & 12 & 1.0000 & 1.0000 & 0.0000 & 12 / 12 & 0 / 0 & 0 \\
short\_extract & 12 & 12 & 1.0000 & 1.0000 & 0.0000 & 12 / 12 & 0 / 0 & 0 \\
long128\_crossdoc & 4 & 4 & 0.7500 & 0.7500 & 0.0000 & 3 / 3 & 0 / 0 & 1 \\
long128\_multi\_target & 4 & 12 & 0.8333 & 0.8333 & 0.0000 & 2 / 2 & 0 / 0 & 0 \\
long512\_crossdoc & 4 & 4 & 0.2500 & 0.5000 & +0.2500 & 1 / 2 & 1 / 0 & 2 \\
long512\_multi\_target & 4 & 12 & 0.9167 & 0.8333 & $-$0.0833 & 3 / 2 & 0 / 1 & 0 \\
boundary\_1m & 2 & 2 & 0.5000 & 1.0000 & +0.5000 & 1 / 2 & 1 / 0 & 0 \\
multi\_turn & 12 & 12 & 0.9167 & 0.9167 & 0.0000 & 11 / 11 & 0 / 0 & 1 \\
\textbf{Total} & \textbf{54} & \textbf{70} & \textbf{0.8704} & \textbf{0.9012} & \textbf{+0.0309} & \textbf{45 / 46} & \textbf{2 / 1} & \textbf{7} \\
\end{longtable}
\endgroup

\end{document}